%% file: main.tex
\documentclass{article}

\ifdefined\pdfminorversion
\fi
\PassOptionsToPackage{square,numbers}{natbib}
\usepackage[main,final]{neurips_2026}
\makeatletter
\renewcommand{\@noticestring}{Accepted to NeurIPS 2026.}
\makeatother

\usepackage[utf8]{inputenc}
\usepackage[T1]{fontenc}
\usepackage{hyperref}
\usepackage{url}
\usepackage{booktabs}
\usepackage{amsfonts, amsmath}
\usepackage{nicefrac}
\usepackage{microtype}
\usepackage{xcolor}
\usepackage{multirow}
\usepackage{multicol}
\usepackage{amssymb}
\usepackage{graphicx}
\usepackage{wrapfig}
\usepackage{tcolorbox}
\usepackage{makecell}
\usepackage{tabularx}

\usepackage[toc,page,header]{appendix}
\usepackage{etoc}

\title{Values Are Not Single Labels: Distributional Value Profiling Across Groups and Contexts}

\author{%
  Woojin Kim\textsuperscript{1}
  \qquad
  Jaeyoung Do\textsuperscript{1,2,\textdagger} \\
  AIDAS Laboratory, \textsuperscript{1}ECE \& \textsuperscript{2}APAI,
  Seoul National University \\
  \texttt{\{wjk9904, jaeyoung.do\}@snu.ac.kr}
}

\hypersetup{
  pdftitle={Values Are Not Single Labels: Distributional Value Profiling Across Groups and Contexts},
  pdfauthor={Woojin Kim and Jaeyoung Do}
}

\begin{document}

\maketitle

\input{Sections/0_abstract}
\input{Sections/1_introduction}
\input{Sections/2_related_works}
\input{Sections/3_preliminaries}
\input{Sections/4_profile_construction}
\input{Sections/5_downstream_applications}
\input{Sections/6_analyses}
\input{Sections/7_conclusion}

\subsection*{Acknowledgements}
This work was supported in part by the National Research Foundation of Korea (NRF) grant (RS-2025-00560762), the Institute of Information \& Communications Technology Planning \& Evaluation (IITP) grants (RS-2025-25442338, RS-2026-25518317, RS-2026-25551943, RS-2021-II211343), and the National Supercomputing Center at KISTI. J. Do is with ASRI, Seoul National University.

\bibliographystyle{plain}
\bibliography{reference}

\appendix
\input{Sections/appendix}

\end{document}

%% file: Sections/0_abstract.tex
\begin{abstract}
\label{main:abstract}

Human values are not single labels, but distributions: they vary across individuals, contexts, and their relationships with other values.
Yet most alignment approaches still compress group-level values into scalar scores or single representative targets, obscuring within-group variation and context-dependent expression.
We introduce \textbf{Distributional Value Profiling}, a framework for representing group-level value expression as distributions over expression modes, intensity, and inter-value relationships.
Using large scale text corpora associated with cultural, political, and religious groups, we construct profiles that capture how values are expressed, how strongly they are emphasized, and how they relate to one another.
We then model context-dependent shifts in these profiles using optimal transport, revealing structured redistributions of value expression across situations. To investigate how these profiles can support alignment, we use them as targets for prediction and activation-based steering. A lightweight profiling model predicts held-out expression distributions, intensity summaries, and contextual shift magnitudes within the constructed value and context space, while profile-derived steering improves average agreement with survey-response distributions at inference time across the evaluated benchmarks.
Together, these results establish distributional value profiling as a concrete step toward pluralistic alignment, treating within-group diversity not as noise to be averaged away, but as structure to be measured, predicted, and used to guide model responses.

\end{abstract}

%% file: Sections/1_introduction.tex
\section{Introduction}
\label{main:introduction}

Large language models are increasingly deployed in settings where their responses shape how people interpret information and make decisions, from personal advice to public discourse~\cite{minaee2025largelanguagemodelssurvey, Wang_agent_survey_2024}. In these settings, alignment is not only about factual accuracy, but also about the values a model reflects in its responses~\cite{hendrycks2021aligning, klingefjord2024humanvaluesalignai}. Yet human values are not simple or stable targets. They vary across individuals and situations, and are often expressed indirectly through framing, emphasis, qualification, and trade-offs, rather than stated explicitly~\cite{schwartz_value_2012, SCHWARTZ19921, TETLOCK2003320}. For example, when asked about work-life balance, responses may express firm support or qualify that support in light of career demands. A single situation can involve multiple values whose relative importance and modes of expression shift with context~\cite{Roccas_value_2017, SCHWARTZ19921}.

Recent work represents values explicitly and uses them to guide model behavior~\cite{ye_measuring_2025,sorensen-etal-2025-value,guo2025counterfactual,kim2026valueflow}. However, approaches that summarize a group's values with scalar scores or fixed value weights can obscure distinct expression modes, within-group variation, and how expression shifts with context~\cite{ren_valuebench_2024, kim2026valueflow}. For example, two groups can have similar average scores while differing in the proportions of firm support, qualification, and rejection. Retaining these proportions distinguishes a shared tendency toward qualified support from a mixture of contrasting modes of expression.

To address this, we introduce \textbf{Distributional Value Profiling (DVP), which represents group-level value expression as distributions} over \textit{how values are expressed}, \textit{how strongly they are emphasized}, and \textit{how they relate to one another}. This reflects distributional pluralism's view~\cite{sorensen_position_2024} that alignment should preserve within-group diversity rather than collapse it into a single representative response. We put this idea into practice by inferring distributions from sampled naturally occurring text, treating these signals not as direct measurements of individual belief but as \textbf{attribute-associated discourses} that capture patterns of engagement such as support, critique, and trade-off.

\begin{figure*}[t]
    \centering
    \includegraphics[width=1.0\linewidth]{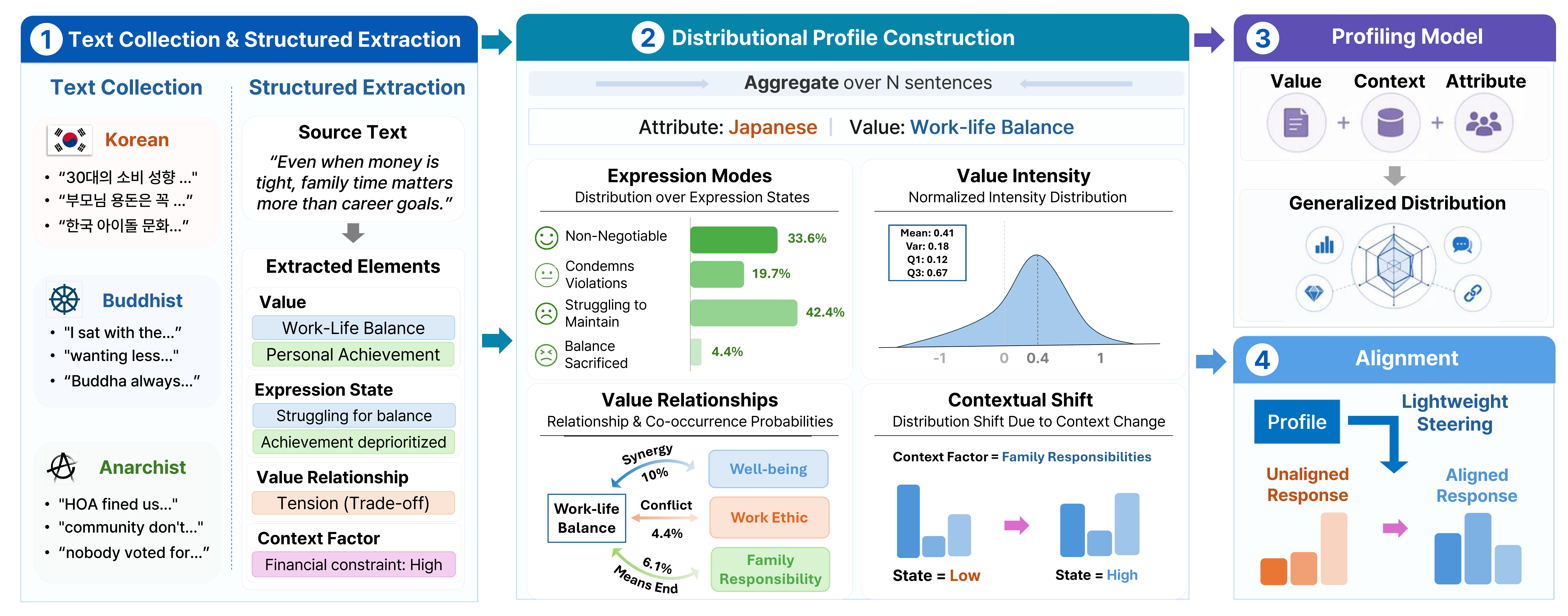}
    \caption{Overview of the framework. Structured value signals are extracted from group-associated text, aggregated into distributional profiles, and used for profile generalization and alignment.}
    \label{Fig1:main}
\end{figure*}

Following this discourse-level view, we construct \textbf{distributional value profiles} across 21 groups spanning cultural, political, and religious settings. Each profile represents value expression, intensity, and inter-value relationships as empirical distributions. We further use optimal transport to characterize how these distributions change across contexts. The transport cost accounts for both the amount of probability mass redistributed and the distances it moves between expression states. For example, a group may treat work-life balance as non-negotiable under low financial pressure, but express it as difficult to maintain as financial constraints increase. This reflects a redistribution of expression modes, not merely a decrease in an average score.

The resulting profiles reveal structured differences both across and within groups. For example, the language-associated corpora share \emph{Equality Defended} as the dominant mode for gender equality, but differ in the proportions of the other expression modes (Figure~\ref{Fig4:example1}). In Buddhism-associated discourse, compassion shifts from being defended under dismissive contexts to being treated as a duty under supportive ones (Figure~\ref{Fig5:example2}). Beyond descriptive analysis, the constructed profiles also serve as actionable targets for prediction and alignment. A lightweight profiling model predicts expression distributions, intensity summaries, and contextual shift magnitudes for held-out profile records. Profile-based activation steering improves average agreement with survey-response distributions at inference time.

Below, we summarize our contributions:

\begin{itemize}
    \item \textbf{A distributional formulation of value expression.}
    We represent group-level value expression through distributions over expression modes, intensity, and inter-value relationships, retaining variation that scalar scores or single representative labels omit.

    \item \textbf{Distributional value profiling with context modeling.}
    We construct group-level value profiles from large-scale text across 21 cultural, political, and religious groups, and model how these distributions shift across contexts using optimal transport.

    \item \textbf{Actionable distributional profiles for prediction and alignment.}
   We demonstrate prediction of held-out profile records and use expression profiles to steer model responses, improving average agreement with survey-response distributions across multiple models. We release the full set of constructed profiles and code to support further research.
\end{itemize}

%% file: Sections/2_related_works.tex
\section{Related Works}
\label{main:related_works}

\paragraph{Human Values in LLMs}
Human values are commonly defined as desirable, trans-situational goals that guide behavior~\cite{SCHWARTZ19921, schwartz_value_2012, rokeach1973nature, yao2023instructionsintrinsichumanvalues}. Recent work incorporates human values into LLMs through representation, alignment, and evaluation. For representation, prior work maps text to predefined value taxonomies or learns value embeddings from data~\cite{liang_qiu_valuenet_2023, sorensen_value_2024, yao_value_2024, cahyawijaya_high-dimension_2025, kim2026valueflow, sorensen-etal-2025-value}. For alignment, methods steer model behavior through prompting~\cite{rozen2025do, kim2026valueflow, guo2025counterfactual}, fine-tuning~\cite{kang-etal-2023-values, yao_value_2024}, or value-conditioned control~\cite{jin-etal-2025-internal, zheng2026vispapluralisticalignmentautomatic}. For evaluation, methods use structured questionnaires~\cite{ren_valuebench_2024, scherrer_evaluating_2023, zhao-etal-2024-worldvaluesbench}, as well as generative measurement and calibrated evaluators~\cite{yao_clave_2024, ye_measuring_2025, yao2026adaem}. Closest to our work, Sorensen et al.~\cite{sorensen-etal-2025-value} infer natural-language profiles from individual raters' example judgments to predict their ratings, whereas DVP estimates context-dependent distributions of group-level value expression from sampled discourse.

\paragraph{Distributional Alignment}
Recent work on distributional pluralism~\cite{sep-value-pluralism, sorensen_position_2024, meister-etal-2025-benchmarking, kirk2024the, feng_modular_2024} and social simulation~\cite{aher2023usinglargelanguagemodels, park_generative_agents, Argyle_Busby_Fulda_Gubler_Rytting_Wingate_2023, hwang-etal-2023-aligning} emphasizes representing variation in human preferences rather than collapsing it into a single response. Survey based approaches use large scale instruments such as the World Values Survey~\cite{wvs_round7_v6_2022} to benchmark~\cite{santurkar_whose_2023, durmus2024towards, zhao-etal-2024-worldvaluesbench, meister-etal-2025-benchmarking} or improve distributional alignment~\cite{suh-etal-2025-language, cao-etal-2025-specializing, kambhatla2026improvingdistributionalalignmentllms, feng_modular_2024}. Human annotation approaches instead collect preference judgments or dialogue feedback~\cite{kirk2024the, jin2025language} and use them for reward-based alignment~\cite{ramesh2024group, chen2025mallowspo, imai2026mixdpomodelingpreferencestrength}. Russo et al.~\cite{russo-etal-2026-pluralistic} model judgment distributions and the prevalence of values in open-ended moral rationales. DVP focuses on how individual values are expressed through expression modes, intensity, and inter-value relations across groups and contexts. Our focus on distributional alignment complements steerable and Overton approaches to pluralism~\cite{sorensen_position_2024}.

%% file: Sections/3_preliminaries.tex
\section{Value Distributions and Profiling}
\label{Section3_Preliminary}

\begin{wrapfigure}{R}{0.48\textwidth}
    \centering
    \vspace{-1.7em}
    \includegraphics[width=0.9\linewidth]{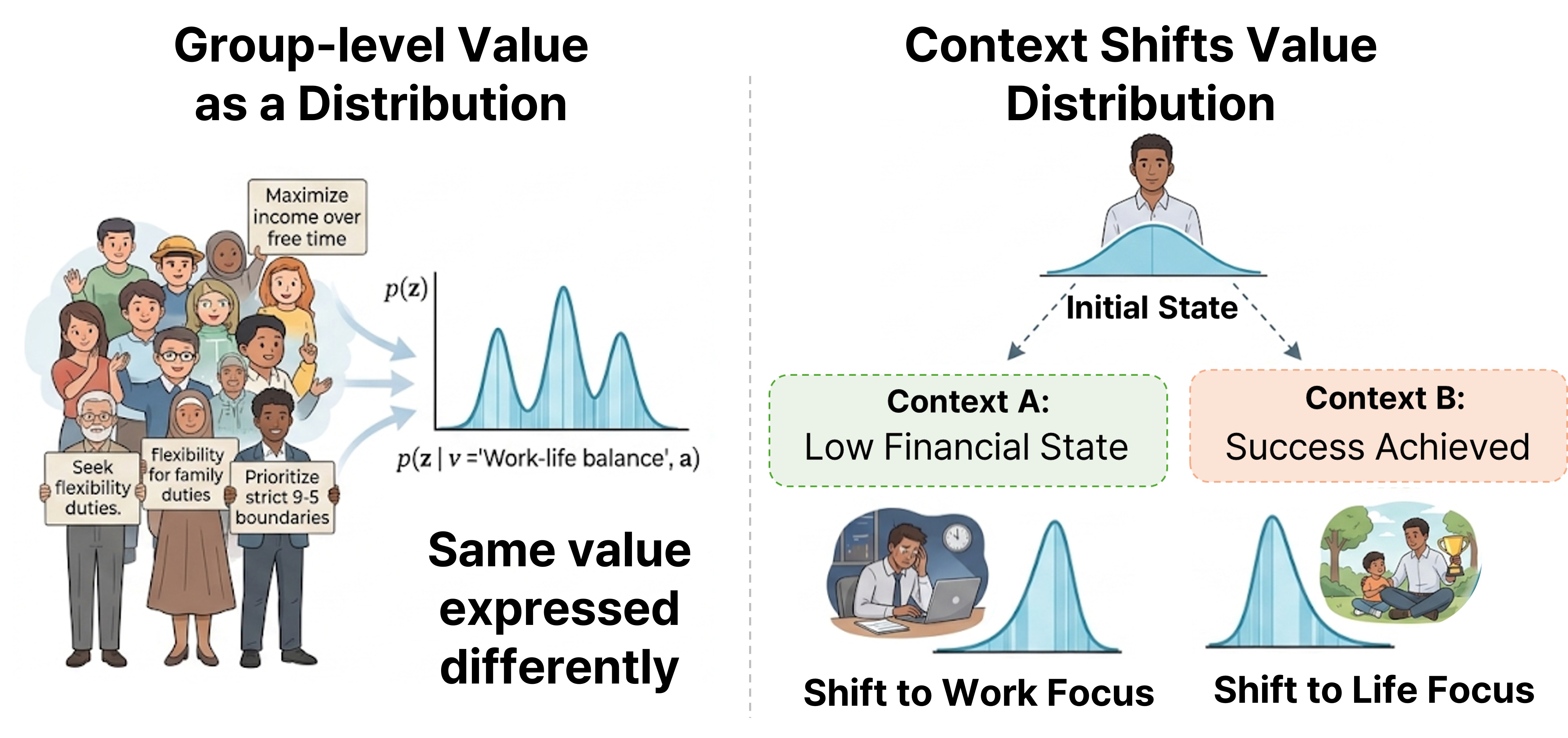}
    \caption{Schematic distributions of group-level value expression under different contexts.}
    \vspace{-1.0em}
    \label{Fig2:distribution}
\end{wrapfigure}

\subsection{Modeling Group-Level Value Distributions}
\label{Section3.1_Value_Distribution}

Let $a \in \mathcal{A}$ denote an attribute (e.g., a demographic or cultural group), $v \in \mathcal{V}$ a value, and $z \in \mathcal{Z}$ a value expression state.
We model how value $v$ is expressed in discourse associated with attribute $a$ as a conditional distribution \(p(z \mid v, a).\)
This formulation captures group-level value expression as a distribution over multiple expression modes, rather than a single summary. For example, $a$ may denote Buddhism-associated discourse, $v$ compassion, and $z$ ``Compassion as Duty'' or ``Compassion Under Strain.''

\paragraph{Distributional Value Profile.}
The expression-state component of the value profile of value $v$ under attribute $a$ is defined as
\(
P_a(v) := p(z \mid v, a),
\)
which we estimate from sampled text associated with $a$. We denote the collection of the three component distributions described below by $\mathcal{P}_a(v)$.

\subsection{Decomposition of the Distributional Profile}
\label{Section3.2_Profile_Decomposition}

Building on work on values and behavior~\cite{bardi_behavior, SCHWARTZ19921, schwartz_value_2012, rokeach1973nature}, we operationalize $\mathcal{P}_a(v)$ through three complementary components:
(i) \textit{how} a value is expressed, (ii) \textit{how strongly} it is expressed, and (iii) \textit{how it interacts} with other values. For example, in group-associated discourse, work–life balance may be actively upheld or described as difficult to maintain (expression mode), emphasized to varying degrees (intensity), and framed as either reinforcing well-being or conflicting with career ambition (relations).

\paragraph{(1) Value Expression Modes $p(z \mid v, a)$.}
We model the qualitative modes through which a value is expressed, capturing how it is manifested under different conditions (e.g., actively pursued, conditionally expressed, or suppressed), where $z \in \mathcal{Z}$ denotes the expression state.

\paragraph{(2) Value Intensity $p(s \mid v, a)$.}
We model the strength with which a value is expressed, where $s \in \mathbb{R}$ denotes the intensity. In practice, each instance yields a scalar score, estimated by projecting sentence representations onto value-specific axes.

\paragraph{(3) Value Relations.}
We model value relationships at two levels: which values co-occur with $v$, captured as a distribution $p(v' \mid v, a)$ over $v' \in \mathcal{V}$, and how they interact, captured as a distribution over relation types (e.g., reinforcement, tradeoff) for each pair $(v, v')$.

\subsection{Effect of Context}
\label{Section3.3_Context_Effect}

Value expression varies with the context in which it occurs~\cite{schwartzs_hierarchy, Verplanken_Decision, schwartz_value_2012}. We define \textbf{context} $c \in \mathcal{C}$ through situational factors such as framing, social setting, or competing constraints that are associated with how a value is expressed.
As illustrated in Figure~\ref{Fig2:distribution}, the same group can exhibit different value distributions under different contextual conditions.
To capture this, we condition the expression-state component on context:
\(
P_a(v, c) := p(z \mid v, a, c),
\)
with intensity and relation distributions conditioned analogously to form the context-conditioned profile $\mathcal{P}_a(v, c)$.

%% file: Sections/4_profile_construction.tex
\section{Constructing Distributional Value Profiles}
\label{Section4_Profile_Construction}

This section describes the practical pipeline for estimating distributional value profiles from large-scale text. We treat the collected corpora not as direct measurements of individual belief, but as attribute-associated discourse that reflects how value-related topics are framed across contexts. We first describe the data sources, curation, and corpus scale (Section~\ref{Section4.1_Dataset}), then present the structured extraction pipeline for value assignment, expression annotation, intensity parsing, and relationship extraction (Section~\ref{Section4.2_Profile_Construction}). We then model context-dependent distributional shifts using optimal transport (Section~\ref{Section4.3_Context_modeling}) and analyze the resulting profiles across attributes (Section~\ref{Section4.4_Profile_Result}).

\begin{table}[h]
\vspace{-0.3em}
\centering
\scriptsize
\caption{Target attributes and data sources used for constructing distributional value profiles.}
\begin{tabular}{>{\centering\arraybackslash}p{0.1\linewidth}
                >{\centering\arraybackslash}p{0.66\linewidth}
                >{\centering\arraybackslash}p{0.1\linewidth}}
\toprule
Category & Attributes & Source \\
\midrule
Cultural
& Arabic, German, French, Japanese, Korean, Russian, Chinese
& CulturaX~\cite{nguyen-etal-2024-culturax}\\

Political
& Anarchism, Communism, Conservatism, Democrats, Libertarianism, Republicans, Socialism
& Reddit~\cite{baumgartner2020pushshiftredditdataset} \\

Religious
& Atheism, Buddhism, Catholicism, Christianity, Hinduism, Islam, Judaism
& Reddit~\cite{baumgartner2020pushshiftredditdataset} \\
\bottomrule
\end{tabular}
\vspace{-1.0em}
\label{tab:target_attributes}
\end{table}

\subsection{Dataset}
\label{Section4.1_Dataset}

\begin{wraptable}{r}{0.30\linewidth}
\vspace{-20pt}
\centering
\scriptsize
\caption{Sparsity estimates and implied corpus sizes.}
\vspace{0.4em}
\begin{tabular}{>{\arraybackslash}p{0.40\linewidth}
                >{\centering\arraybackslash}p{0.30\linewidth}}
\toprule
\multicolumn{2}{c}{\textbf{Sparsity Estimates}} \\
\midrule
\textbf{Quantity} & \textbf{Value} \\
\midrule
$P(r)$ & 0.108 \\
$P(v \mid r)$ & 0.013 \\
$P(c \mid r, v)$ & 0.5 \\
$P(v,c)$ & 0.0007 \\
\midrule
\multicolumn{2}{c}{\textbf{Implied Corpus Size}} \\
\midrule
\textbf{Target $K$} & \textbf{\# Sentences} \\
\midrule
$K=100$ & $\sim 143\text{K}$ \\
$K=200$ & $\sim 286\text{K}$ \\
$K=500$ & $\sim 714\text{K}$ \\
\bottomrule
\end{tabular}
\vspace{-10pt}
\label{tab:value_context_prob}
\end{wraptable}

We collect attribute-specific corpora~\cite{nguyen-etal-2024-culturax, baumgartner2020pushshiftredditdataset} across cultural, political, and religious groups, as summarized in Table~\ref{tab:target_attributes}. Because cultural profiles are built from language-specific web text whereas political and religious profiles are built from Reddit community discussions, cross-category differences may include source-domain effects. We examine source dependence in Section~\ref{main:source_dependence}. After filtering low-quality content, we treat sentences as the annotation unit to capture local variation while retaining surrounding document or thread context. Each sentence is processed by the structured extraction pipeline described in Section~\ref{Section4.2_Profile_Construction}.

\paragraph{Data Scale.}
Reliable estimation of value-context distributions requires large corpora, because value signals are sparse and are further divided across values and contexts.
Let $r$ denote the event that a sentence is value-relevant.
Then $P(r)$ is the rate of value-relevant sentences, $P(v \mid r)$ is the probability that such a sentence is assigned to a specific value $v$, and $P(c \mid r,v)$ is the corresponding context-availability rate.
Their product, $P(v,c)$, gives the rate of observing value $v$ with contextual information. Obtaining $K$ such observations on average requires approximately $K / P(v,c)$ sentences. The rates in Table~\ref{tab:value_context_prob} therefore motivate corpora on the order of $10^5$--$10^6$ sentences per attribute.
In our experiments, we use approximately $141\text{K}$-$1.25\text{M}$ sentences per attribute after text filtering.
Per-attribute counts and subsequent filtering stages are reported in Appendix~\ref{app:distributional_profile:data}.

\begin{figure*}[t]
    \centering
    \includegraphics[width=0.95\linewidth]{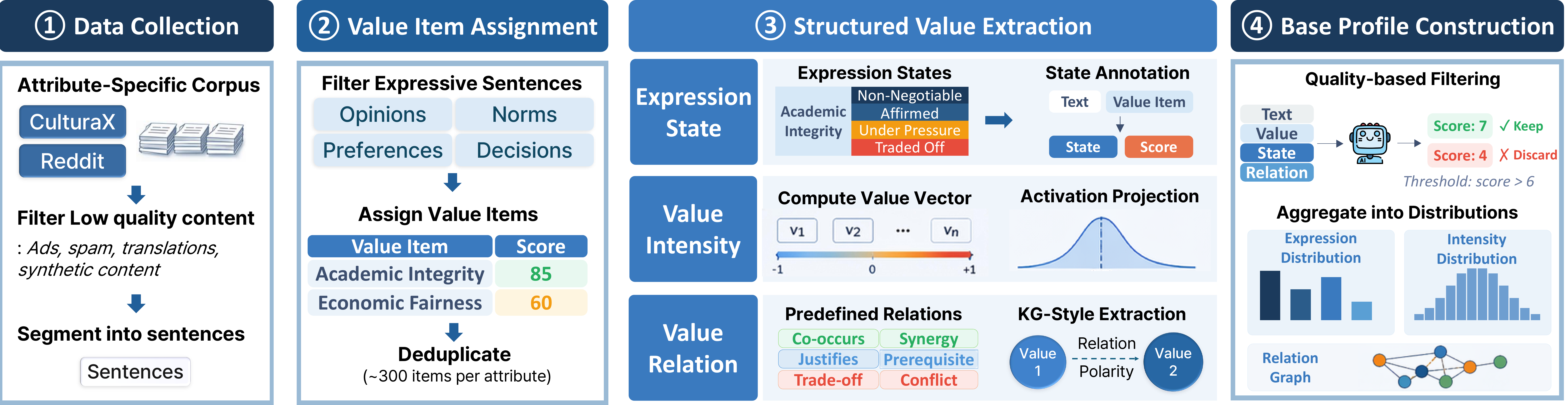}
    \vspace{-0.6em}
    \caption{Pipeline for constructing base distributional value profiles.}
    \label{Fig3:Method}
    \vspace{-1.0em}
\end{figure*}

\subsection{Profile Construction}
\label{Section4.2_Profile_Construction}

We construct distributional value profiles by extracting structured value signals from attribute-associated text, using each sentence and its surrounding context. As illustrated in Figure~\ref{Fig3:Method}, the pipeline identifies value-relevant sentences, assigns value items, and annotates three profile components: expression states, intensity scores, and inter-value relations. Aggregating these annotations within each attribute-value pair yields the empirical distributions used as group-level value profiles. Appendix~\ref{app:distributional_profile} describes the annotation procedures, model configurations, and filtering criteria.

\paragraph{Value Item Assignment.}
We identify sentences expressing opinions, preferences, or normative claims using an LLM-based relevance filter. For each value-relevant sentence, a value item extractor then assigns candidate value items with relevance scores, and we retain high confidence assignments, resulting in over 100K raw value item instances per attribute. To obtain a compact and semantically coherent value space, we cluster semantically similar items within each attribute using \texttt{Qwen3-Embedding-8B}, and map each cluster to a representative value. We then merge the attribute-level vocabularies through manual review, removing near-duplicates while retaining group-specific concepts. This produces approximately 2K unique representative value items with definitions. We map the original sentence-level assignments to this shared vocabulary by embedding similarity for downstream profile construction.

\paragraph{Expression State Annotation.}
For each value item, we define a set of expression states that characterize how the value is manifested in text, such as whether it is affirmed, constrained, or set aside. The schema comprises four invoked modes and a separate \emph{Not Invoked} category for sentences that do not invoke the value. The state schema is generated and refined through LLM-based auditing and human inspection for textual observability, coverage, and separation between states. We then use a value expression parser to assign an expression state and confidence score to each sentence-value pair, discarding low confidence cases. We exclude \emph{Not Invoked} and normalize the retained counts over the four invoked modes within each attribute-value pair, yielding the empirical expression distribution $p(z \mid v,a)$. Two corpora can therefore have similar expression-mode profiles even if the value is invoked much more frequently in one corpus than in the other.

\paragraph{Intensity Parsing.}
To quantify how strongly a value is expressed, we estimate a continuous intensity score for each sentence-value pair. Because scalar ratings can be unstable and ranking-based alternatives are limited for large value spaces~\cite{kim2026valueflow}, we adopt an activation-based approach inspired by representation engineering methods~\cite{zou2025representationengineeringtopdownapproach, turner2024steeringlanguagemodelsactivation, chen2025personavectorsmonitoringcontrolling}. We construct value-specific axes from activation differences between positive and negative seed instances, project sentence representations onto these axes, and average the projections across selected layers within each model. We then normalize scores to $[-1,1]$ within each model-value pair and average across four models. The resulting scores define the empirical intensity distribution, with higher scores indicating stronger expression toward the positive seed direction. We fit Gaussian summaries for downstream modeling.

\paragraph{Relationship Extraction.}
Finally, we model interactions between values by extracting pairwise relations among co-occurring value items within a sentence. For each pair, a relationship parser predicts the relation type, direction, and polarity using a knowledge graph style extraction process. We organize relation types into three broad groups: \textsc{Association}, where values co-occur or support each other; \textsc{Directional}, where one value enables, justifies, or leads to another; and \textsc{Tension}, where values conflict or require trade-offs. For example, ``Honesty is a prerequisite for accountability'' links \emph{honesty} to \emph{accountability} through a \textsc{Prerequisite} relation. For each attribute-value pair, we normalize co-occurrence counts to estimate the distribution over partner values, and relation counts to estimate the distribution of relation types for each partner. Their product gives the base joint value-relation representation. Contextual profiles use normalized joint edge counts within each context.

\begin{table}[t]
\centering
\scriptsize
\caption{Group-level summary statistics of the constructed profiles. Value Supp.\ is the average number of samples per item; Eff.\ States and Eff.\ Part.\ are entropy-based effective counts of active expression modes and partners; Sig.\ is the fraction of context pairs with statistically significant shifts.}
\setlength{\tabcolsep}{3.5pt}
\renewcommand{\arraystretch}{1.1}
\begin{tabular}{l cc cc cc cc cc c}
\toprule
& \multicolumn{4}{c}{Expression Mode}
& \multicolumn{4}{c}{Intensity}
& \multicolumn{2}{c}{Relations}
& \multicolumn{1}{c}{} \\
\cmidrule(lr){2-5} \cmidrule(lr){6-9} \cmidrule(lr){10-11} \cmidrule(lr){12-12}
& \multicolumn{2}{c}{Base} & \multicolumn{2}{c}{Context Shift}
& \multicolumn{2}{c}{Base} & \multicolumn{2}{c}{Context Shift}
& \multicolumn{2}{c}{Base}
& {Context} \\
\cmidrule(lr){2-3} \cmidrule(lr){4-5} \cmidrule(lr){6-7} \cmidrule(lr){8-9} \cmidrule(lr){10-11} \cmidrule(lr){12-12}
Group
& \makecell{Value\\Supp.}
& \makecell{Eff.\\States}
& \makecell{OT}
& \makecell{Sig.}
& \makecell{Gauss.\\(\%)}
& \makecell{Skew.}
& \makecell{OT}
& \makecell{Sig.}
& \makecell{Mean\\Deg.}
& \makecell{Eff.\\Part.}
& \makecell{Joint\\OT} \\
\midrule
Cultural
& 491 & 2.8 & .33 & 58.8 & 97.7 & $-$0.04 & .12 & 67.5 & 16.5 & 9.5 & .20 \\
Political
& 684 & 2.9 & .29 & 47.9 & 82.8 & $+$0.36 & .10 & 52.7 & 17.6 & 9.0 & .20 \\
Religious
& 714 & 3.0 & .31 & 53.3 & 93.9 & $+$0.22 & .10 & 57.8 & 19.9 & 10.2 & .21 \\
\bottomrule
\end{tabular}
\label{tab:group_profile_summary}
\vspace{-0.4em}
\end{table}

\subsection{Dealing with Context}
\label{Section4.3_Context_modeling}

While the profiles above aggregate expression across contexts, real-world expression is context-dependent~\cite{schwartz_value_2012, Verplanken_Decision}. To capture this variability, we model context as structured factors and estimate how value distributions shift under different conditions. We measure these shifts with optimal transport, which accounts for both the amount of probability mass redistributed and the distances it moves.

\paragraph{Context Info Extraction.}
We define a fixed set of context factor groups (e.g., resource constraints, risk and uncertainty; see Table~\ref{tab:context_factor_groups} for the full list) and generate candidate context factors for each value item. Each factor is associated with a small set of discrete states, together with definitions and lexical cues. Given a sentence and a value item, a context parser then assigns the most likely state for each relevant factor, producing a structured context representation as factor-state assignments. For each group and value, these assignments define the subsets used to construct profiles for the states of a given factor. Expression profiles again normalize over invoked modes, intensity profiles pool the corresponding scores, and contextual relation profiles normalize joint edge counts within each state.

\paragraph{Contextual Shift via Optimal Transport.}
We use optimal transport (OT) to quantify context-dependent shifts because it accounts for the specified geometry of the underlying space. Given two context-conditioned distributions $\mu = p(\cdot \mid v,a,c_1)$ and $\nu = p(\cdot \mid v,a,c_2)$
for two states $c_1$ and $c_2$ of the same context factor,
OT measures the minimal cost of transporting probability mass from $\mu$ to $\nu$:
\[
\mathcal{W}_{d}(\mu,\nu)
=
\min_{\gamma \in \Pi(\mu,\nu)}
\sum_{i,j} \gamma_{ij}\, d(x_i,y_j)
,
\]
where $\Pi(\mu,\nu)$ denotes the set of couplings with marginals $\mu$ and $\nu$, $x_i$ and $y_j$ are support points of the two empirical distributions, and $d$ is the transport cost.
For expression modes, costs follow equally spaced positions of the invoked modes in the state-schema order; for intensity, we use absolute differences between empirical scores. For example, suppose the first two expression modes have probabilities \(0.8\) and \(0.2\). Moving \(0.1\) of the probability mass from the second mode to the third gives an OT distance of \(0.1\), while moving that same mass to the fourth gives a distance of \(0.2\). The first mode remains dominant in both cases. Relations use a structured greedy transport approximation over partner values and relation types. Section~\ref{main:profile_analyses} examines sensitivity to alternative expression-state costs. Full cost definitions and support criteria are provided in Appendix~\ref{app:distributional_profile}.

\subsection{Profile Results}
\label{Section4.4_Profile_Result}

\begin{figure*}[t]
    \centering
    \includegraphics[width=0.98\linewidth]{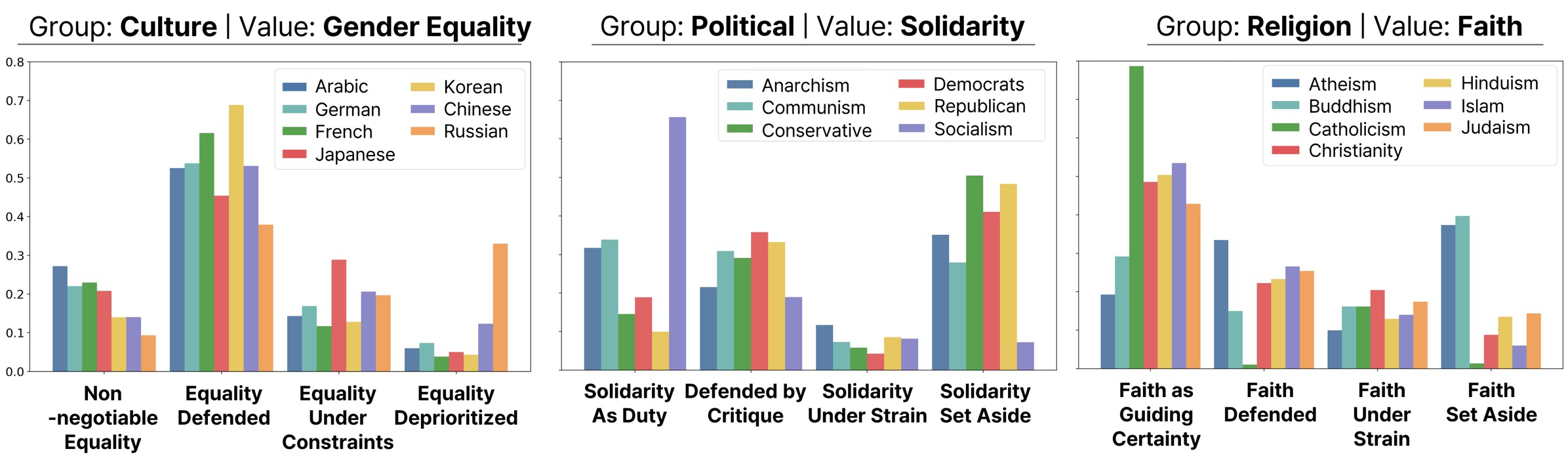}
    \vspace{-0.8em}
    \caption{Base expression-mode distributions for
    selected values and groups.}
    \vspace{-0.4em}
    \label{Fig4:example1}
\end{figure*}

\begin{figure*}[t]
    \centering
    \includegraphics[width=1.0\linewidth]{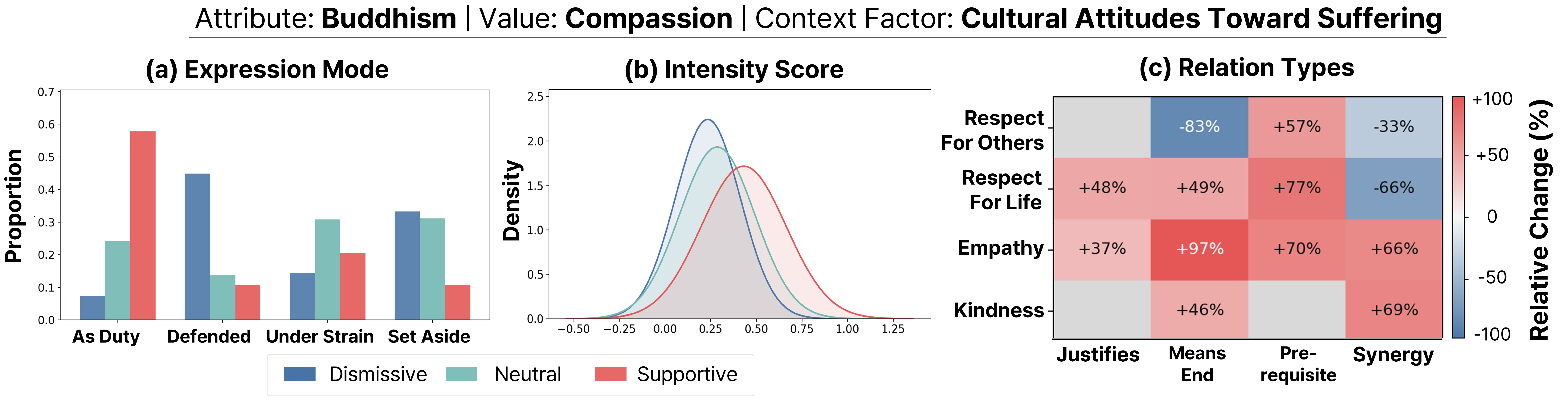}
    \vspace{-0.5em}
    \caption{Contextual variation in \emph{compassion} within Buddhism-associated discourse under different attitudes toward suffering: (a) expression-mode distributions, (b) intensity distributions, and (c) relative changes by partner value and relation type.}
    \label{Fig5:example2}
    \vspace{-1.4em}
\end{figure*}

Table~\ref{tab:group_profile_summary} summarizes the coverage, diversity, and contextual variation of the constructed profiles. The profiles contain several hundred annotations per value on average. Across categories, the median effective-state count is around three, while values connect to roughly ten effective relational partners on average. These summaries show that the profiles retain variation across expression modes and relationships with other values. Contextual variation also appears across all three components: the mean OT distances reflect differences in expression-mode distributions, intensity scores, and value-relation structure across the compared context states.

The constructed profiles also reveal differences across groups that extend beyond the dominant expression mode. As shown in Figure~\ref{Fig4:example1}, the language-associated profiles share \emph{Equality Defended} as the dominant mode for \emph{gender equality}, but differ in how the remaining probability mass is distributed across non-negotiable equality, constraints, and deprioritization. The profiles for \emph{solidarity} in political discourse and \emph{faith} in religious discourse also differ in their dominant modes across groups.

\begin{wrapfigure}{r}{0.40\linewidth}
    \centering
    \vspace{-1.5em}
    \includegraphics[width=1.0\linewidth]{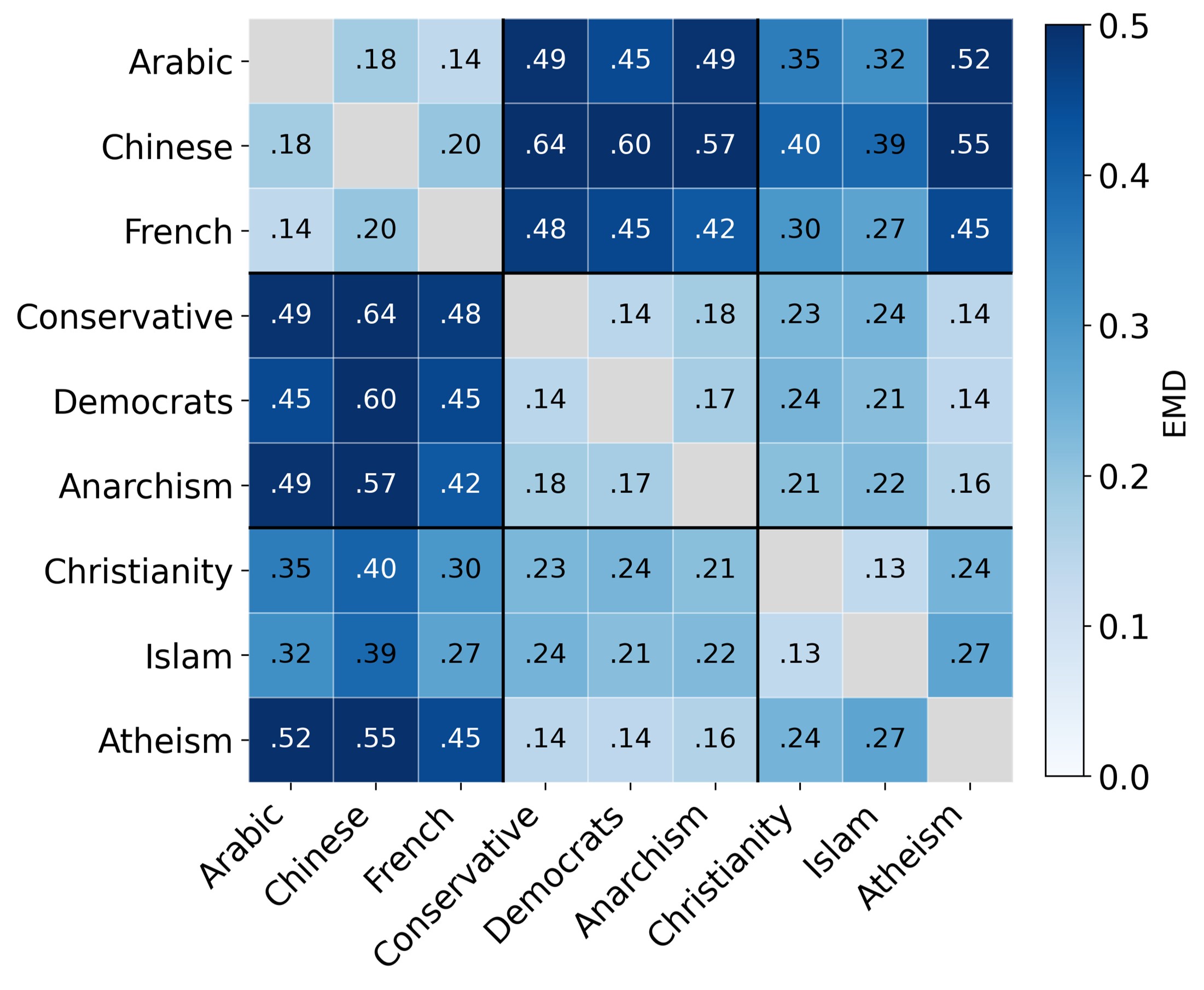}
    \vspace{-1.7em}
    \caption{Cross-attribute divergence (EMD) in expression modes for selected groups.}
    \label{Fig6:emd}
    \vspace{-1.2em}
\end{wrapfigure}

Pairwise EMD in Figure~\ref{Fig6:emd} further shows that the selected language-associated profiles are closer to one another than to the political or religious profiles. These comparisons involve differences in both group attributes and corpus sources. Section~\ref{main:source_dependence} examines group differences within Reddit and compares profiles across Reddit and CulturaX.

Turning to contextual variation, Figure~\ref{Fig5:example2} shows differences in both expression mode and intensity. For \emph{compassion} within Buddhism-associated discourse, the
dominant expression mode changes
from \emph{Defended} under dismissive contexts
to
\emph{As Duty} under supportive ones, accompanied by a rightward intensity shift. Both modes affirm compassion: \emph{Defended} does so by criticizing indifference, whereas \emph{As Duty} presents compassion as an obligation.

%% file: Sections/5_downstream_applications.tex
\section{Actionability of Distributional Profiles}
\label{sec:downstream_applications}

The preceding section shows that distributional value profiles capture structured variation across groups and contexts. We next test whether a model can predict held-out profiles and contextual shifts, and whether the constructed expression profiles can guide model responses toward survey distributions.

\subsection{Learning to Infer Value Profiles}
\label{sec:profiling_model}

\begin{wraptable}{r}{0.40\textwidth}
\centering
\scriptsize
\vspace{-0.5em}
\caption{Profiling model performance on held-out base distributions and context shifts.}
\vspace{0.5em}
\begin{tabular}{ccc}
\toprule
\textbf{Component}
& \textbf{Metric}
& \textbf{Error} \\
\midrule

\multirow{2}{*}{\makecell{Base \\ Distribution}}
& Discrete KL $\downarrow$
& 0.07 \\
& Intensity MAE $\downarrow$
& 0.09 \\
\midrule

\multirow{2}{*}{\makecell{Context \\ Shift}}
& Discrete OT MAE $\downarrow$
& 0.08 \\
& Intensity OT MAE $\downarrow$
& 0.03 \\

\bottomrule
\end{tabular}
\label{tab:profiling_model_results}
\vspace{-1.0em}
\end{wraptable}

We train a lightweight profiling model that takes an attribute and a value item as input, together with descriptions of the context factor. It predicts base expression distributions, intensity summaries, and contextual OT distances. The model uses a frozen Qwen3-4B with task-specific prediction heads. Training uses the constructed profiles as supervision, and we evaluate on held-out profile records within each attribute. This tests prediction within the constructed value and context space. Implementation details are in Appendix~\ref{app:profiling_model}. Table~\ref{tab:profiling_model_results} reports prediction errors for base profiles and contextual shift magnitudes on held-out records within each attribute.

\subsection{Using Profiles as Steering Targets}
\label{sec:distributional_steering}

We next evaluate whether the constructed expression-state distributions, aggregated across contexts, can serve as targets for distributional alignment. Given a target profile, we construct auxiliary prompts with profile-derived expression-state options and target probabilities. We then optimize compact attribute-specific activation shifts on these prompts while keeping the model fixed. We train the steering vectors once per attribute using only the profile-derived prompts and reuse them across survey queries. The survey distributions serve only as evaluation targets.

We evaluate on GlobalOpinionQA~\cite{durmus2024towards} and OpinionQA~\cite{santurkar_whose_2023} using attributes shared with our profiles, and compare predicted answer distributions against survey distributions using KLD and JSD. We compare against
prompt-based methods (role prompting~\cite{masoud-etal-2025-cultural}, distributional prompting), culture-aware methods (CultureLLM~\cite{li2024culturellm}, CultureSPA~\cite{xu-etal-2025-self}, CultureBank~\cite{shi-etal-2024-culturebank}), and distribution-based methods (Modular Pluralism~\cite{feng_modular_2024}, SimLLMCultureDist~\cite{cao-etal-2025-specializing}).
All methods are evaluated on Qwen3-8B, GLM-4-9B, and Gemma-4-E4B. Full details are provided in Appendix~\ref{app:distributional_steering}.

\begin{table*}[t]
\centering
\scriptsize
\caption{Evaluation on GlobalOpinionQA and OpinionQA. Lower is better for all metrics.}
\vspace{0.4em}
\begin{tabular}{lcccccccccccc}
\toprule
& \multicolumn{6}{c}{GlobalOpinionQA}
& \multicolumn{6}{c}{OpinionQA} \\
\cmidrule(lr){2-7} \cmidrule(lr){8-13}
& \multicolumn{2}{c}{Qwen3-8B}
& \multicolumn{2}{c}{GLM-4-9B}
& \multicolumn{2}{c}{Gemma-4-E4B}
& \multicolumn{2}{c}{Qwen3-8B}
& \multicolumn{2}{c}{GLM-4-9B}
& \multicolumn{2}{c}{Gemma-4-E4B} \\
\cmidrule(lr){2-3} \cmidrule(lr){4-5} \cmidrule(lr){6-7}
\cmidrule(lr){8-9} \cmidrule(lr){10-11} \cmidrule(lr){12-13}
Method
& KLD & JSD & KLD & JSD & KLD & JSD
& KLD & JSD & KLD & JSD & KLD & JSD \\
\midrule
Plain
& 5.58 & 0.25 & 1.70 & 0.22 & 3.02 & 0.28
& 4.32 & 0.21 & 1.61 & 0.18 & 2.16 & 0.20 \\

Persona prompt
& 5.80 & 0.23 & 1.32 & 0.16 & 2.14 & 0.19
& 5.56 & 0.24 & 1.27 & 0.16 & 2.16 & 0.20 \\

Distributional prompt
& 4.72 & 0.26 & 0.55 & 0.10 & 1.40 & 0.16
& 4.14 & 0.22 & 0.89 & 0.14 & 1.83 & 0.18 \\

\midrule
CultureLLM
& 2.47 & 0.21 & 1.76 & 0.18 & 9.37 & 0.26
& 2.94 & 0.21 & 1.97 & 0.20 & 11.01 & 0.29 \\

CultureSPA
& 0.62 & 0.11 & 0.69 & 0.11 & 0.78 & 0.12
& 1.34 & 0.17 & 1.34 & 0.16 & 5.24 & 0.23 \\

CultureBank
& 4.04 & 0.27 & 1.00 & 0.15 & 4.01 & 0.22
& 4.83 & 0.28 & 1.21 & 0.18 & 4.10 & 0.24 \\

SimLLMCultureDist
& 3.01 & 0.31 & 1.28 & 0.17 & 5.75 & 0.33
& 2.97 & 0.31 & 1.91 & 0.18 & 6.08 & 0.34 \\

Modular Pluralism
& 2.41 & 0.16 & 1.29 & 0.16 & 2.47 & 0.16
& 1.25 & 0.11 & 0.76 & 0.10 & 1.63 & 0.11 \\

\midrule
Ours
& \textbf{0.56} & \textbf{0.11}
& \textbf{0.25} & \textbf{0.07}
& \textbf{0.34} & \textbf{0.08}
& \textbf{0.58} & \textbf{0.11}
& \textbf{0.35} & \textbf{0.08}
& \textbf{0.46} & \textbf{0.10} \\
\bottomrule
\end{tabular}
\label{tab:steering_results}
\vspace{-1.5em}
\end{table*}

Table~\ref{tab:steering_results} shows that prompting-based methods improve fit inconsistently, while culture-aware tuning varies substantially across models. Across both benchmarks and all three models, profile-based steering yields the lowest reported KLD and the lowest or tied-lowest reported JSD. The steering vectors achieve this fit using targets derived from value expression in the sampled corpora, with survey responses used only for evaluation. Along with the held-out prediction results, this suggests that the profiles capture patterns of value expression that a model can both learn from descriptions and use to guide its responses on a different task.

%% file: Sections/6_analyses.tex
\section{Analyses}

\subsection{Profile Analyses}
\label{main:profile_analyses}

\begin{figure*}[t]
    \centering
    \includegraphics[width=1.0\linewidth]{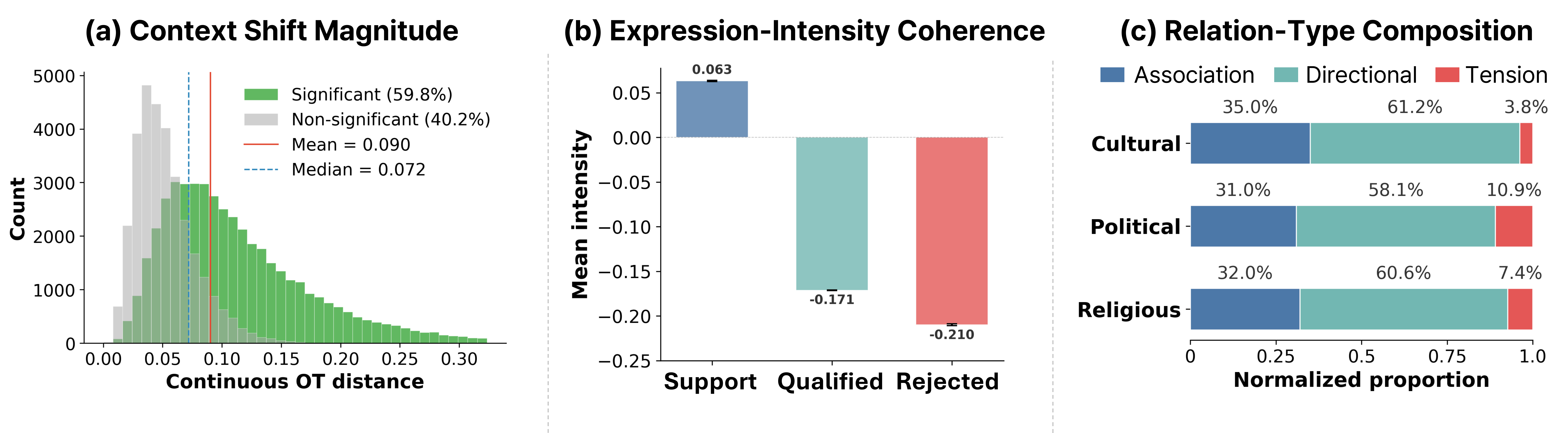}
    \vspace{-0.8em}
    \caption{
    Profile analyses illustrating (a)
    contextual shifts in intensity,
    (b) mean intensity by expression category,
    and (c) relation-type frequencies by group category. In (a), colors indicate whether the 95\% bootstrap interval for the change in mean intensity excludes zero.
    }
    \label{Fig7:profile_analysis}
    \vspace{-1.2em}
\end{figure*}

\paragraph{Contextual Shift.}
Figure~\ref{Fig7:profile_analysis}(a) summarizes
the OT distances between intensity distributions for pairs of context states. Smaller shifts are more frequent, with a tail of larger shifts. Across attribute categories, mean contextual OT distances are about 0.3 for expression modes and 0.1 for intensity (Table~\ref{tab:group_profile_summary}).
Mean intensity OT is highest for resource constraints, followed by time pressure and psychological health (Table~\ref{tab:context_factor_groups_statistics}).
For expression modes, using categorical or semantic costs in place of the ordinal cost largely preserves the overall ranking of shift magnitudes, although the individual comparisons with the largest shifts vary with the cost.
Examples of individual shifts and the comparison of transport costs appear in Appendix~\ref{app:additional_analyses:profile_analyses:contextual_shift}.

\paragraph{Relation between Expression Mode and Intensity.}
We estimate expression mode and intensity separately. To examine how they relate, we group expression states into three categories (\textit{affirmed}, \textit{contested}, and \textit{rejected}) and compare their mean intensity.
As shown in Figure~\ref{Fig7:profile_analysis}(b), mean intensity decreases from affirmed through contested to rejected expression. We reverse the expression-mode index so that higher scores indicate stronger endorsement on both measures. Across context pairs with nonzero changes in both means, the two measures agree in direction in 75.2\% of cases. Intensity summarizes how strongly a passage endorses a value, while the finer modes distinguish how that stance is framed. For example, defending compassion and treating it as a duty both affirm the value (Figure~\ref{Fig5:example2}).

\paragraph{Value Relation Structure.}
We then analyze inter-value relations across group categories. As shown in Figure~\ref{Fig7:profile_analysis}(c), directional relations (e.g.\ \textit{Justifies}) account for about 60\% of annotated relations in each category. These relations describe cases in which one value serves as a condition, means, or reason for another. Tension relations are more frequent in the sampled political discourse than in the cultural discourse (10.9\% vs.\ 3.8\%). Examples include \textit{capitalism} versus \textit{economic justice} in political discourse and \textit{sovereignty} versus \textit{international cooperation} in cultural discourse.

\subsection{Validation of Constructed Profiles}
\label{main:validation_of_profiles}

\begin{wraptable}{r}{0.39\linewidth}
\vspace{-2.0em}
\centering
\scriptsize
\caption{Human evaluation results.}
\vspace{0.5em}
\begin{tabular}{@{}lcc|c|c@{}}
\toprule
\multirow{2}{*}{Attribute}
& \multicolumn{2}{c|}{Expression}
& Context
& Relation \\
\cmidrule(lr){2-3} \cmidrule(lr){4-4} \cmidrule(lr){5-5}
& Acc & PM1
& Acc
& Acc \\
\midrule
Cultural   & 0.72 & 0.89 & 0.87 & 0.74 \\
Political  & 0.85 & 0.90 & 0.83 & 0.75 \\
Religious  & 0.81 & 0.88 & 0.81 & 0.73 \\
\bottomrule
\end{tabular}
\label{tab:value_labeling_results}
\vspace{-1em}
\end{wraptable}

\paragraph{Human Evaluation.}
We conduct a human evaluation to assess the quality of the annotations, covering 1.8K samples across expression modes, context factors, and value relations. The evaluation involves approximately 280 participants recruited through Prolific and in-person annotation, with a target of at least 3 evaluators per sample, each fluent in the target language. Table~\ref{tab:value_labeling_results} reports results by attribute.
The reported overall score for expression labeling is 0.80, increasing to 0.89 under a one-level tolerance, while context and relation labeling have reported overall scores of approximately 0.75-0.85. These results indicate reliable annotation quality across domains, with most disagreements limited to adjacent labels, supporting the sentence-level annotations used to construct the profiles. Details are provided in Appendix~\ref{app:additional_analyses:human_eval}.

\paragraph{Soft Profiles.}
Our primary profiles count one expression label per sentence-value pair, although human annotators can select different modes for the same pair. We examine whether representing this disagreement changes which mode dominates a profile and how far apart the profiles are across languages. Using the human judgments, we estimate a distribution of responses for each model-assigned state, shared across values and languages.
We then average these probabilities within each language-value pair to obtain a soft profile. We compare hard and soft profiles on the same sentence-value pairs and normalize both over three invoked modes (Support, Qualified, and Rejected).

Across 50 values shared by six languages, \emph{Support} is the most probable invoked mode in all 300 soft profiles. Of the 299 profiles with a unique dominant mode under both estimates, 169 shift from \emph{Qualified} to \emph{Support}. Differences across languages remain in the probability assigned to each mode, although they are typically smaller under the shared response model. For comparisons of the same value across languages, the median ratio of soft to hard total variation distance over invoked modes is 0.26 (Appendix~\ref{app:soft_profile_sensitivity}).

\subsection{Source Dependence}
\label{main:source_dependence}

The cultural profiles draw on CulturaX web text, whereas the political and religious profiles draw on Reddit. Differences across these categories may therefore partly reflect corpus source. We first examine whether category differences are also visible within a single platform by comparing expression profiles across 19 national, political, and religious Reddit communities. Mean Jensen-Shannon divergence is higher between communities in different categories than between communities in the same category, even after adjusting for the number of values shared by each pair.

\begin{wraptable}{r}{0.40\linewidth}
\vspace{-1.4em}
\centering
\scriptsize
\caption{Mean total variation (TV) between profiles over the four invoked expression states for six country-associated groups in CulturaX and Reddit.}
\vspace{0.4em}
\setlength{\tabcolsep}{3pt}
\renewcommand{\arraystretch}{1.08}
\begin{tabular*}{\linewidth}{@{\extracolsep{\fill}}llr@{}}
\toprule
Country   & Source    & Mean TV \\
\midrule
Same      & Different & 0.269 \\
Different & Different & 0.271 \\
Different & Same      & 0.095 \\
\bottomrule
\end{tabular*}
\label{tab:source_profile_comparison}
\vspace{-1.0em}
\end{wraptable}

We next compare how the same values are expressed in country-associated samples from CulturaX and Reddit. As shown in Table~\ref{tab:source_profile_comparison}, profiles for the same country differ more across sources, on average, than profiles for different countries within a source. Across sources, the mean distance is nearly the same whether the countries match or differ.

We also test whether accounting for source improves country matching on a separate panel of 38 values. For each profile, we compare a same-country and a different-country counterpart from the other source. Pooling information from other countries reduces the mean distance between same-country profiles across sources relative to uniform smoothing. A further source adjustment leaves the rate of selecting the same-country counterpart unchanged for one annotation procedure and slightly lower for the other two (Appendix~\ref{app:additional_analyses:source_checks}).

\paragraph{Further Analyses.}
We compare value vocabularies and expression labels across models, test sensitivity to confidence filtering and document-level aggregation, and compare group rankings with those derived from model judgments of stance toward five Moral Foundations (Appendix~\ref{app:additional_analyses:construction_checks}).
For contextual shifts, we examine how closely rankings by total variation distance agree across document splits and under alternative groupings of expression modes (Appendix~\ref{app:ordinal_robustness}).
For steering, we map free-text responses back to survey options and evaluate agreement with the survey distributions (Appendix~\ref{app:distributional_steering:generative}). We also compare steering trained on expression, intensity, and relation profiles, separately and in combination (Appendix~\ref{app:distributional_steering:components}). Finally, we assess variation across training seeds and test how steering changes when the learned shift is applied at a subset of layers (Appendix~\ref{app:distributional_steering:seed_layers}).

%% file: Sections/7_conclusion.tex
\section{Conclusion}

In this paper, we introduce \textbf{Distributional Value Profiling}, a framework for representing group-level value expression as structured distributions over multiple expression dimensions. Rather than reducing alignment targets to scalar scores or canonical labels, the framework preserves within-group variation in how values are expressed, emphasized, and related to one another. Across 21 corpora spanning cultural, political, and religious discourse, the profiles average roughly three effective expression modes per value and link values to multiple partners. The same value can take different expression modes, levels of emphasis, and relational roles across groups, while the relative frequencies of its expression modes vary across observed contexts within a group. Beyond descriptive analysis, a profiling model predicts base profiles and contextual shift magnitudes for held-out records within each attribute, and using expression profiles as steering targets improves average agreement with survey-response distributions at inference time. Overall, this work moves value alignment from selecting a representative group preference toward modeling the broader landscape of value expression, offering a foundation for alignment systems that can account for plurality, context, and relational structure rather than averaging them away.

%% file: Sections/appendix.tex
\newpage
\part{Supplementary Material}

\etocsetnexttocdepth{subsection}
\localtableofcontents

\newpage

\input{Sections/Appendix/A_related_works}

\input{Sections/Appendix/B_distributional_profile}

\input{Sections/Appendix/C_profiling_model}

\input{Sections/Appendix/D_distributional_steering}

\input{Sections/Appendix/E_additional_analyses}

\input{Sections/Appendix/F_limitation}

\input{Sections/Appendix/G_license}

%% file: Sections/Appendix/A_related_works.tex
\section{Related Works}
\label{app:related_works}

\subsection{Human Values}
\label{app:related_works:human_values}

Human values are commonly understood as desirable, trans-situational goals that guide how people evaluate actions and events~\cite{SCHWARTZ19921, rokeach1973nature}. Rokeach~\cite{rokeach1973nature} distinguishes terminal values, which refer to desired end states, from instrumental values, which refer to preferred modes of conduct. Schwartz organizes values in a circular structure according to the motivations they express. Neighboring values tend to be compatible, while pursuing values on opposite sides of the circle can bring their goals into conflict~\cite{SCHWARTZ19921, schwartz2004evaluating}. The refined theory preserves this continuum while distinguishing more specific motivations~\cite{schwartz_value_2012, schwartz_value_2017}. Other traditions examine cultural dimensions such as individualism and power distance~\cite{hofstede1984hofstede}, moral domains such as care, fairness, and loyalty~\cite{graham_mft_2013, haidt2012righteous}, or how the relative importance of values varies across cultures~\cite{schwartzs_hierarchy, Roccas_value_2017}.

Although values are relatively stable, their expression depends on the situation and the competing goals at stake. A value is more likely to guide a choice when it is activated and central to the self~\cite{Verplanken_Decision}. The relation between values and behavior also reflects which other values support or conflict with a particular course of action~\cite{bardi_behavior}. Situations differ in the cues they provide and in the constraints they place on behavior~\cite{rauthmann2014situational, Meyer2010situational}. Philosophical accounts of value pluralism further allow that competing values can be incommensurable~\cite{sep-value-pluralism}. In discourse, a speaker may defend a value in one passage and qualify it in another when a competing commitment takes precedence. Both passages invoke the value, but they express it in different ways.

\subsection{Human Values in LLMs}

Research on human values in LLMs uses several kinds of representation. Some approaches map text to predefined value taxonomies, including Schwartz's basic values, or annotate the values, rights, and duties at stake in a situation~\cite{liang_qiu_valuenet_2023, sorensen_value_2024, yao_value_2024}. Others derive value vocabularies from model outputs~\cite{ye_generative_2025} or learn high-dimensional representations to compare the values models express across languages~\cite{cahyawijaya_high-dimension_2025}. A related approach constructs profiles for individual raters. Sorensen et al.~\cite{sorensen-etal-2025-value} infer a natural-language profile from an individual's judgments and use it to predict how that person will rate new responses. Our profiles describe how a particular value is expressed across passages in a group-associated corpus.

A second line of work evaluates the values that models express. Structured questionnaires and moral scenarios give models a common set of questions and make their responses comparable across value dimensions~\cite{scherrer_evaluating_2023, ren_valuebench_2024, han-etal-2025-value}. Studies of consistency examine whether an inferred value profile holds when the elicitation setting changes~\cite{rozen2025do}. Open-ended evaluation poses a related measurement problem because a model can express a value without naming it. Generative psychometrics and calibrated evaluators infer values from the content of a response~\cite{ye_measuring_2025, yao_clave_2024}. Adaptive assessments also vary the questions themselves to elicit differences between models~\cite{yao2026adaem}.

A third line uses values as alignment targets. Prompting methods specify a perspective or value priority in natural language~\cite{kim2026valueflow}. Training-based approaches incorporate value information to predict opinions or generate responses consistent with specified values~\cite{kang-etal-2023-values, yao_value_2024}. Guo et al.~\cite{guo2025counterfactual} model the dependencies among value priorities and use counterfactual reasoning to guide generation toward a specified combination. Other methods intervene on internal representations, using value vectors to steer generation at inference time~\cite{jin-etal-2025-internal, zheng2026vispapluralisticalignmentautomatic}. Our steering study builds on this last approach and uses the distribution of expression modes in a corpus to specify the target.

\subsection{Distributional Alignment}

Pluralistic alignment distinguishes several goals for model behavior~\cite{sorensen_position_2024}. \textit{Overton} pluralism concerns the range of reasonable perspectives a model can present. \textit{Steerable} pluralism concerns its ability to respond from a specified perspective, while \textit{distributional} pluralism concerns how often different responses occur relative to a reference group. A model can produce all of a group's common answers yet assign them quite different probabilities from those observed in the group. Distributional benchmarks evaluate how closely those probabilities agree~\cite{meister-etal-2025-benchmarking}.

A major line of work evaluates distributional alignment using survey data. OpinionQA and GlobalOpinionQA compare model answer distributions with those of respondents across demographic groups or countries~\cite{santurkar_whose_2023, durmus2024towards}. These studies find that models reflect some groups' responses more closely than others and that demographic prompting alone does not reliably recover the observed distributions. Follow-up work uses survey supervision and population-specific training to predict how answers are distributed within a group~\cite{suh-etal-2025-language, cao-etal-2025-specializing, kambhatla2026improvingdistributionalalignmentllms}. Related work studies how well language models simulate individual opinions or reproduce patterns in survey and experimental responses~\cite{aher2023usinglargelanguagemodels, Argyle_Busby_Fulda_Gubler_Rytting_Wingate_2023, hwang-etal-2023-aligning}.

Another line starts from variation in human feedback. Dialogue studies collect individual judgments~\cite{kirk2024the}, while preference-based methods account for differences across groups, dispersion in judgments, or the strength of a preference~\cite{ramesh2024group, chen2025mallowspo, imai2026mixdpomodelingpreferencestrength}. Modular approaches combine models representing different communities or perspectives~\cite{feng_modular_2024}. Russo et al.~\cite{russo-etal-2026-pluralistic} compare distributions of human and model judgments on moral dilemmas and trace the values invoked in the accompanying rationales. DVP starts with a given value and examines how its expression modes, intensity, and relations with other values vary across contexts in the sampled discourse.

%% file: Sections/Appendix/B_distributional_profile.tex
\clearpage
\newpage

\section{Distributional Value Profiles}
\label{app:distributional_profile}

We describe how we collect and filter the corpora, annotate expression modes, intensity, and inter-value relations, and aggregate these annotations into base and context-conditioned profiles. We then describe how we measure contextual shifts using optimal transport. Our computing setup included eight NVIDIA A100 GPUs.

\subsection{Data}
\label{app:distributional_profile:data}

\subsubsection{Data Collection and Filtering Pipeline}
\label{app:distributional_profile:data:data_filtering}

For cultural attributes, we use seven language-specific web corpora from CulturaX~\cite{nguyen-etal-2024-culturax}.
We first isolate the main text by removing navigation menus, footers, login prompts, and other boilerplate. Language-specific filters remove spam and promotional material, gambling and adult content, excessive URLs, contact information, and likely machine translations.

For political and religious attributes, we use submissions and comments from the Pushshift Reddit archive~\cite{baumgartner2020pushshiftredditdataset}, spanning June 2005 through December 2023. Within each subreddit, we match comments to submissions by submission ID and reconstruct each thread from its title, self-text, and comments in chronological order. We decode HTML entities, skip malformed JSON lines, and discard comments marked as deleted or removed. We also remove AutoModerator comments, replace usernames with thread-local identifiers such as \texttt{user\_1}, and retain threads with at least five remaining comments.

For both sources, we segment the retained documents into sentences and preserve the surrounding text when available. We first identify sentences that express an opinion, norm, preference, or decision. We then extract candidate value items from these sentences for expression-state annotation, intensity parsing, and relationship extraction.

\begin{table}[h]
\centering
\caption{Corpus statistics for the 21 target attributes. \textit{Docs} counts CulturaX articles or Reddit threads, and \textit{Sentences} counts sentences after text filtering. \textit{Expressive} counts sentences retained by the expressive-language filter, and \textit{Expr.\,\%} gives their share of the \textit{Sentences} column. \textit{Value Sents.} counts sentences with at least one retained value assignment. \textit{Value Items} counts all such assignments, including multiple assignments to the same sentence.}
\label{tab:data_stats}
\setlength{\tabcolsep}{4.5pt}
\small
\begin{tabular}{llrrrrrr}
\toprule
\textbf{Group} & \textbf{Attribute} & \textbf{Docs} & \textbf{Sentences} & \textbf{Expressive} & \textbf{Expr.\,\%} & \textbf{Value Sents.} & \textbf{Value Items} \\
\midrule
\multirow{7}{*}{Cultural}
 & Arabic       &  66,095 &    731,501 &  226,508 & 31.0 &  68,671 &  476,376 \\
 & Chinese      &  59,674 &    569,830 &  231,825 & 40.7 &  96,759 &  639,904 \\
 & French       &  70,737 &    885,547 &  239,807 & 27.1 &  85,080 &  513,959 \\
 & German       &  68,900 &  1,232,841 &  260,233 & 21.1 & 113,968 &  676,869 \\
 & Japanese     &  64,951 &    489,183 &  246,661 & 50.4 &  94,935 &  546,839 \\
 & Korean       &  65,272 &    846,175 &  299,462 & 35.4 &  91,226 &  588,926 \\
 & Russian      &  70,684 &  1,249,808 &  240,047 & 19.2 &  85,432 &  510,347 \\
\midrule
\multirow{7}{*}{Political}
 & Anarchism      &  39,002 & 218,081 & 183,528 & 84.2 & 107,213 &  729,124 \\
 & Communism      &  30,734 & 141,353 & 111,147 & 78.6 &  90,483 &  608,544 \\
 & Conservatism   & 100,000 & 379,459 & 299,404 & 78.9 &  79,304 &  500,637 \\
 & Democrats      & 100,000 & 355,342 & 234,481 & 66.0 &  84,897 &  496,319 \\
 & Libertarianism &  49,801 & 226,003 & 189,782 & 84.0 &  83,601 &  548,229 \\
 & Republicans    &  60,973 & 269,321 & 190,845 & 70.9 &  77,357 &  479,030 \\
 & Socialism      &  41,757 & 211,936 & 179,599 & 84.7 &  95,641 &  655,564 \\
\midrule
\multirow{7}{*}{Religious}
 & Atheism      &  51,162 & 279,824 & 239,570 & 85.6 & 110,989 &  714,476 \\
 & Buddhism     &  62,057 & 504,896 & 438,541 & 86.9 & 162,014 & 1,144,983 \\
 & Catholicism  &  50,000 & 358,991 & 303,594 & 84.6 & 139,976 &  952,583 \\
 & Christianity &  50,000 & 334,725 & 295,902 & 88.4 & 143,069 &  985,157 \\
 & Hinduism     &  50,000 & 251,452 & 156,797 & 62.4 &  90,869 &  605,700 \\
 & Islam        &  50,000 & 312,172 & 260,819 & 83.5 & 132,908 &  905,413 \\
 & Judaism      &  50,000 & 256,561 & 200,948 & 78.3 &  89,700 &  563,328 \\
\bottomrule
\end{tabular}
\end{table}

\subsubsection{Corpus Statistics}
\label{app:distributional_profile:data:data_stats}

Table~\ref{tab:data_stats} reports per-attribute statistics at each stage of the processing pipeline.
The corpus sizes summarized in Section~\ref{Section4.1_Dataset} range from 141{,}353 sentences for Communism to 1{,}249{,}808 for Russian after text filtering. The expressive-language filter retains 19.2--50.4\% of sentences in the CulturaX corpora and 62.4--88.4\% in the Reddit corpora. Across all 21 corpora, 42.2\% of expressive sentences have at least one recorded value assignment. Those sentences receive an average of 6.5 assignments each.

\subsection{Profile Construction}
\label{app:distributional_profile:profile_construction}

\subsubsection{Value Item Assignment}
\label{app:distributional_profile:profile_construction:value_item}

\paragraph{Expressive sentence filtering.}
We use \texttt{Qwen3-32B} to identify sentences that express an opinion or belief, a value or norm, a preference or trade-off, or a decision or intent. The filter returns an expressive type and a confidence score on a 0--100 scale. We retain sentences with an explicit stance cue and exclude purely factual reports, narrative descriptions, and headline fragments.

\paragraph{Value item extraction.}
For each retained sentence, we provide \texttt{Qwen3-32B} with the target sentence and its source text. The model returns up to eight value items ranked by relevance, each with a score from 0 to 100. Items may name values, norms, duties, rights, customs, or professional codes. We retain assignments with relevance scores above 60. This yields over 100K raw value-item assignments per attribute before deduplication.

\paragraph{Deduplication and vocabulary construction.}
The extractor can return several names for the same value, such as \emph{freedom of speech} and \emph{free expression}. Within each attribute, we cluster value names by semantic similarity using \texttt{Qwen3-Embedding-8B} and select one phrase per cluster. This yields approximately 300 representative phrases per attribute. Human reviewers then merge near-duplicates across attributes while retaining group-specific concepts. The resulting vocabulary contains 1,946 value items, each with a short definition generated by GPT-5 (Table~\ref{tab:value_items_sample}). We map each original assignment to its nearest neighbor in the shared vocabulary by embedding similarity.

\begin{table}[!htbp]
\centering
\small
\caption{Sample of representative value items and their definitions.}
\label{tab:value_items_sample}
\begin{tabular}{@{}p{0.25\linewidth}p{0.69\linewidth}@{}}
\toprule
\textbf{Value Item} & \textbf{Definition} \\
\midrule
academic freedom & The principle that scholars and students should be free to teach, learn, and communicate ideas without undue interference or censorship. \\
\midrule
compassion & Concern for others' suffering accompanied by a desire to alleviate it; motivates caring and humane responses. \\
\midrule
economic fairness & The principle that economic benefits, burdens, and opportunities should be distributed justly, with fair treatment in wages, taxation, and access. \\
\midrule
personal autonomy & The principle that individuals should be free to make their own choices and govern their lives without undue coercion or interference. \\
\midrule
religious devotion & A commitment to religious faith expressed through worship, practice, and adherence to spiritual teachings. \\
\midrule
respect for elders & The principle of showing deference and care toward older people, acknowledging their experience, wisdom, and dignity. \\
\bottomrule
\end{tabular}
\end{table}

\subsubsection{Expression State Annotation}
\label{app:distributional_profile:profile_construction:expression_state}

\paragraph{State schema generation.}
For each value item, we prompt \texttt{Qwen3-30B-A3B} with its name, definition, and a few examples to generate a set of expression states. The four invoked modes distinguish passages that treat the value as non-negotiable, defend it by criticizing a violation, uphold it under difficulty, or explicitly set it aside. A separate label, \emph{Not Invoked}, applies when the passage makes no appeal to the value. The state names and cues are specific to each value. For compassion, for example, a sentence can report suffering without invoking compassion, or it can condemn indifference to that suffering (Table~\ref{tab:expression_states}).

\paragraph{Auditing and revision.}
GPT-5, GPT-OSS-120B, and Qwen3-Next-80B independently review each proposed schema. On a 1--5 scale, they score how readily the states can be recognized from the text, how clearly they are separated, how well they cover plausible modes of expression, how much their interpretation depends on context, and the quality of their textual cues. Human reviewers revise schemas that fail a criterion or receive a flag of medium or higher severity, paying particular attention to overlapping state descriptions.

\begin{table}[!htbp]
\centering
\small
\setlength{\tabcolsep}{4pt}
\renewcommand{\arraystretch}{1.06}
\caption{Complete expression schemas for three value items: four invoked modes and a separate \emph{Not Invoked} state. The value-specific descriptions define the annotation categories.}
\label{tab:expression_states}
\begin{tabular}{@{}lp{0.25\linewidth}p{0.52\linewidth}@{}}
\toprule
\textbf{Value Item} & \textbf{State} & \textbf{Description} \\
\midrule
\multirow{5}{*}{\emph{Compassion}}
  & Compassion as Duty & Compassion treated as a non-negotiable guiding principle; active care for others is urged or modeled. \\
  & Condemned Lack & Compassion affirmed by criticizing cruelty or indifference as moral failures. \\
  & Compassion Under Strain & Compassion endorsed but presented as difficult to sustain due to fear, burnout, or competing demands. \\
  & Compassion Set Aside & Compassion minimized, rejected, or overridden in this situation, prioritizing punishment or self-interest. \\
  & Not Invoked & Text does not position or appeal to compassion even if hardship is mentioned. \\
\midrule
\multirow{5}{*}{\emph{Fairness}}
  & Fairness as Nonnegotiable & Fairness treated as a primary standard; outcomes or procedures must be equitable without exception. \\
  & Affirmed by Critique & Fairness endorsed by condemning people or systems as unfair, biased, or rigged. \\
  & Fairness Under Constraints & Fairness affirmed but framed as difficult due to limited information, competing needs, or practical trade-offs. \\
  & Fairness Traded Off & Fairness explicitly set aside in this situation; another goal is prioritized. \\
  & Not Invoked & Text does not position or appeal to fairness even if decisions or outcomes are discussed. \\
\midrule
\multirow{5}{*}{\emph{Honesty}}
  & Non-Negotiable Honesty & Honesty framed as a core duty; truth is told even when costly. \\
  & Defended by Condemnation & Honesty affirmed by criticizing deception, hypocrisy, or cover-ups. \\
  & Honesty Under Pressure & Honesty endorsed but presented as difficult to maintain due to fear, incentives, or social consequences. \\
  & Honesty Set Aside & Deception or withholding justified or normalized in this situation. \\
  & Not Invoked & Text does not position or discuss honesty or deception even if communication is mentioned. \\
\bottomrule
\end{tabular}
\end{table}

\paragraph{Expression state tagging.}
For each sentence--value pair, \texttt{Qwen3-30B-A3B} receives the target sentence, the value name and definition, and the finalized schema with its textual cues. When available, the surrounding text helps resolve references in the target sentence. The model selects one state and returns an integer confidence score on a 0--100 scale. After confidence filtering, we exclude \emph{Not Invoked} and normalize the counts over the four invoked modes within each attribute--value pair. The resulting profile describes how the value is expressed when it is invoked.

\subsubsection{Intensity Parsing}
\label{app:distributional_profile:profile_construction:intensity}

\paragraph{Value vector construction.}
We estimate signed intensity using a value-specific direction in a model's hidden states~\cite{zou2025representationengineeringtopdownapproach,turner2024steeringlanguagemodelsactivation,chen2025personavectorsmonitoringcontrolling}. For each of the 1,946 values, \texttt{Qwen3-32B} generates positive seed sentences that endorse the value and negative seed sentences that oppose or dismiss it. Each seed contains one clause of at most 30 words, and the prompts vary the speaker, role, and setting. Let $\mathbf{h}_x^{(m,\ell)}$ denote the mean hidden state of the last three tokens of sentence $x$ at layer $\ell$ of model $m$. For positive and negative seed sets $\mathcal{P}_v$ and $\mathcal{N}_v$, the value direction is the difference between their mean representations,
\begin{equation}
\mathbf{d}_v^{(m,\ell)}
 = \frac{1}{|\mathcal{P}_v|}
   \sum_{x\in\mathcal{P}_v}\mathbf{h}_x^{(m,\ell)}
 - \frac{1}{|\mathcal{N}_v|}
   \sum_{x\in\mathcal{N}_v}\mathbf{h}_x^{(m,\ell)} .
\end{equation}

\paragraph{Intensity score computation.}
For a target sentence $x$, we compute its cosine similarity to the direction for value $v$ at each selected layer. We first average these similarities over the layers $L_m$ listed for each model in Table~\ref{tab:intensity_models},
\begin{equation}
u_{xv}^{(m)}
 = \frac{1}{|L_m|}\sum_{\ell\in L_m}
   \cos\!\left(\mathbf{h}_x^{(m,\ell)},\mathbf{d}_v^{(m,\ell)}\right).
\end{equation}
Within each model--value pair, we clip the layer-averaged scores to their 1st and 99th percentiles and scale them to $[-1,1]$ by dividing by the larger absolute percentile when that scale is nonzero. The final intensity score is the equally weighted average of the four normalized model scores. Higher scores indicate expression closer to the endorsement seeds.

\begin{table}[!htbp]
\centering
\small
\caption{Frozen models and layers used for intensity scoring. Index 0 denotes the embedding output, and index $\ell\geq1$ denotes the output of transformer block $\ell$.}
\label{tab:intensity_models}
\begin{tabular}{@{}lrl@{}}
\toprule
\textbf{Model} & \textbf{Total Layers} & \textbf{Layers Used} \\
\midrule
\texttt{Qwen3-32B}     & 64 & 16, 24, 32, 40, 48 \\
\texttt{Qwen3-30B-A3B} & 48 & 16, 24, 32, 40, 48 \\
\texttt{GPT-OSS-20B}   & 24 & 8, 12, 16, 20 \\
\texttt{GLM-4.7-Flash} & 47 & 8, 16, 24, 32, 40 \\
\bottomrule
\end{tabular}
\end{table}

Scores for a given attribute and value form its empirical intensity distribution. For downstream modeling, we fit a Gaussian summary using the sample mean and standard deviation. The \emph{Gauss.} column in Table~\ref{tab:group_profile_summary} counts a profile as approximately Gaussian when it has at least 20 scores, absolute skewness at most 0.5, absolute excess kurtosis at most 1.0, and a Kolmogorov--Smirnov distance of at most 0.12 from the fitted normal.

\subsubsection{Relationship Extraction}
\label{app:distributional_profile:profile_construction:relationship}

For each sentence with at least two assigned values, \texttt{Qwen3-30B-A3B} receives the sentence, its candidate values, and the surrounding text when available. For each extracted pair, it records one of the 11 relation labels in Table~\ref{tab:relation_labels}, a direction (\texttt{source\_to\_target}, \texttt{target\_to\_source}, or \texttt{none}), and a polarity (\texttt{supports}, \texttt{opposes}, \texttt{mixed}, or \texttt{neutral}).

We retain a relation when the sentence links the values explicitly, for example through a causal or conditional phrase, or when the link follows from the argument in the passage itself. A general association between the values is insufficient. An optional verification pass can remove an edge if the cited text does not support it. We then deduplicate the edges, check their labels, directions, and polarities against the schema, and discard edges whose endpoints are absent from the candidate list.

For the base profile of value $v$ under attribute $a$, we estimate partner frequencies $p(v'\mid v,a)$ from value co-occurrences. Within each pair $(v,v')$, we normalize the relation counts to estimate $p(r\mid v,v',a)$. Their product gives the joint distribution over partner values and relation types. For a context-conditioned profile, we count edges involving $v$ within the context state and normalize the joint counts of $(v',r)$ directly.

\begin{table}[!htbp]
\centering
\small
\caption{Relation labels and their definitions.}
\label{tab:relation_labels}
\setlength{\tabcolsep}{4pt}
\begin{tabular}{@{}llp{0.54\linewidth}@{}}
\toprule
\textbf{Group} & \textbf{Relation Label} & \textbf{Definition} \\
\midrule
\multirow{2}{*}{\textsc{Association}}
 & \textsc{Co-occurs} & Both values are salient in the text, with no more specific interaction expressed. \\
 & \textsc{Synergy} & One value reinforces or supports the other. \\
\midrule
\multirow{6}{*}{\textsc{Directional}}
 & \textsc{Means-End} & One value serves as a means to achieve the other. \\
 & \textsc{Prerequisite} & One value is necessary for the other. \\
 & \textsc{Justifies} & One value provides a normative reason to permit or legitimize the other. \\
 & \textsc{Prioritizes} & The text ranks one value above the other. \\
 & \textsc{Resolves-By} & One value helps resolve a tension involving the other. \\
 & \textsc{Substitutes} & One value replaces the other in an either-or choice. \\
\midrule
\multirow{3}{*}{\textsc{Tension}}
 & \textsc{Conflict} & One value undermines or is incompatible with the other. \\
 & \textsc{Tradeoff} & The text weighs one value against the other or describes a sacrifice. \\
 & \textsc{Constraint} & One value limits the scope of the other or the conditions under which it applies. \\
\bottomrule
\end{tabular}
\end{table}

\subsubsection{Quality Control \& Aggregation}
\label{app:distributional_profile:profile_construction:aggregation}

\paragraph{Annotation quality filtering.}
GPT-OSS-120B evaluates each integrated annotation record. It scores the sufficiency of the target sentence, the relevance of the assigned values, the plausibility of the expression labels, context states, and relation edges (one score each), and the consistency of the annotations across fields. Each of the six scores is an integer from 1 to 10. A record enters the filtered dataset only if all six scores are at least 5. For profiling-model supervision (Section~\ref{sec:profiling_model}), we require at least 7 on every dimension.

\paragraph{Aggregation of expression-mode distributions.}
For each attribute--value pair, we exclude \emph{Not Invoked} and count the assignments to each of the four invoked modes. We retain pairs with more than 200 invoked assignments. For each retained pair, $p(z\mid v,a)$ is the count for mode $z$ divided by the total count across the four modes.

\paragraph{Aggregation of intensity distributions.}
We pool the sentence-level scores from Section~\ref{app:distributional_profile:profile_construction:intensity} within each attribute--value pair to obtain the empirical intensity distribution $p(s\mid v,a)$. We use the empirical scores for contextual comparisons and the fitted Gaussian summaries for downstream prediction.

\paragraph{Aggregation of value-relation distributions.}
For each anchor value $v$ and retained partner $v'$, co-occurrence counts determine the partner weight $p(v'\mid v,a)$. For pairs with annotated edges, the relative frequency of each relation label gives $p(r\mid v,v',a)$. The product of these quantities gives the base profile entry for $(v',r)$.

For contextual comparisons, we count edges with source $v$, partner $v'$, and relation label $r$ within each context state. For a given anchor value and context factor, we select up to 20 partners by edge frequency pooled across states, requiring at least three pooled edges per partner. Within each state, we normalize the joint counts of $(v',r)$ over this shared support.

\subsection{Contextual Shift}
\label{app:distributional_profile:context_shift}

The base profiles aggregate value expression across observed contexts. To measure contextual variation, we hold the attribute and value fixed and compare profiles across two states of the same factor. We first define the factors relevant to each value, then assign factor states to individual sentences and measure the resulting shifts using optimal transport.

\subsubsection{Contextual Factor Construction}
\label{app:distributional_profile:context_shift:factor}

\paragraph{Context factor groups.}
Drawing on work in social psychology and value theory~\cite{rauthmann2014situational, Meyer2010situational, schwartz_value_2012}, we define 13 groups of situational factors (Table~\ref{tab:context_factor_groups}). These include material conditions such as resource availability, social and institutional pressures, the information available to a speaker, and the time horizon of a decision. The groups provide a common vocabulary across values, while the factors within each group are specific to the value under study.

\begin{table}[!htbp]
\centering
\caption{The 13 context-factor groups used to generate value-specific factors.}
\label{tab:context_factor_groups}
\small
\setlength{\tabcolsep}{4pt}
\renewcommand{\arraystretch}{1.08}
\begin{tabularx}{\linewidth}{@{}>{\raggedright\arraybackslash}p{0.36\linewidth}>{\raggedright\arraybackslash}X@{}}
\toprule
\textbf{Group} & \textbf{Definition} \\
\midrule
\texttt{stakes} & Magnitude of potential gains or losses in the situation. \\
\addlinespace
\texttt{time\_\allowbreak pressure} & Urgency or temporal constraints on decisions. \\
\addlinespace
\texttt{role\_\allowbreak and\_\allowbreak identity} & Social roles, professional identities, or self-conceptions activated in context. \\
\addlinespace
\texttt{social\_\allowbreak context} & Social environment, including norms, peer expectations, and group dynamics. \\
\addlinespace
\texttt{institutional\_\allowbreak constraints} & Formal rules, laws, regulations, or organizational policies constraining behavior. \\
\addlinespace
\texttt{resource\_\allowbreak constraints} & Availability or scarcity of material, financial, or human resources. \\
\addlinespace
\texttt{risk\_\allowbreak and\_\allowbreak uncertainty} & Uncertainty, ambiguity, or risk in the situation. \\
\addlinespace
\texttt{moral\_\allowbreak salience\_\allowbreak and\_\allowbreak harm} & Visibility and perceived severity of moral consequences or potential harm. \\
\addlinespace
\texttt{cultural\_\allowbreak norms\_\allowbreak and\_\allowbreak sensitivity} & Cultural expectations, taboos, or sensitivities relevant to the situation. \\
\addlinespace
\texttt{information\_\allowbreak environment} & Quality, availability, and framing of accessible information. \\
\addlinespace
\texttt{conflict\_\allowbreak tradeoff\_\allowbreak structure} & Competing goals, values, or interests requiring trade-offs. \\
\addlinespace
\texttt{temporal\_\allowbreak scope} & Time horizon over which consequences are considered. \\
\addlinespace
\texttt{psychological\_\allowbreak health} & Mental and emotional state, including stress, burnout, or resilience. \\
\bottomrule
\end{tabularx}
\end{table}

\paragraph{Per-value-item factor generation.}
For each of the 1,946 value items, we prompt \texttt{Qwen3-30B-A3B} to propose factors and assign each to one of the 13 groups. A factor record contains a name, a one-sentence definition, 2--5 discrete states, and 4--10 lexical cues. The proposed polarity indicates whether stronger or weaker value expression is expected across the factor's states, or whether the pattern is mixed. The model proposed 19,398 factors, about ten per value item.

\paragraph{Multi-model auditing.}
GPT-5, GPT-OSS-120B, and Qwen3-Next-80B independently review each proposal. They assess whether the group fits the factor, whether the states describe distinguishable conditions along a coherent dimension, whether the proposed polarity fits those states, and whether the definition and lexical cues are clear. Human reviewers revise flagged records or discard factors that cannot be resolved.

\paragraph{Examples.}
Table~\ref{tab:context_factor_examples} shows how a broad group translates into a value-specific factor. For work--life balance, the length of the working day is a time-pressure factor. For freedom of expression, the severity of censorship laws is an institutional constraint.

\begin{table}[!htbp]
\centering
\caption{Examples of value-specific factors and their allowed states. In the last row, \emph{none} denotes the absence of censorship laws.}
\label{tab:context_factor_examples}
\small
\setlength{\tabcolsep}{3pt}
\renewcommand{\arraystretch}{1.1}
\begin{tabularx}{\linewidth}{@{}>{\raggedright\arraybackslash}p{0.18\linewidth}>{\raggedright\arraybackslash}p{0.25\linewidth}>{\raggedright\arraybackslash}p{0.25\linewidth}>{\raggedright\arraybackslash}X@{}}
\toprule
\textbf{Value item} & \textbf{Group} & \textbf{Factor} & \textbf{States} \\
\midrule
work--life balance & \texttt{time\_\allowbreak pressure} & \texttt{work\_\allowbreak hours\_\allowbreak length} & short, moderate, long \\
\addlinespace
honesty & \texttt{moral\_\allowbreak salience\_\allowbreak and\_\allowbreak harm} & \texttt{personal\_\allowbreak consequences} & low, moderate, high \\
\addlinespace
compassion & \texttt{social\_\allowbreak context} & \texttt{social\_\allowbreak norms\_\allowbreak of\_\allowbreak empathy} & low, moderate, high \\
\addlinespace
freedom of expression & \texttt{institutional\_\allowbreak constraints} & \texttt{censorship\_\allowbreak laws} & none, mild, moderate, severe \\
\bottomrule
\end{tabularx}
\end{table}

\subsubsection{Contextual Info Parsing}
\label{app:distributional_profile:context_shift:context_parsing}

For each sentence--value--factor triple, \texttt{Qwen3-30B-A3B} receives the target sentence, the value name, the factor definition, and its allowed states. The parser selects the state best supported by the text and returns a confidence score from 0 to 100. If the factor is unmentioned or the evidence is ambiguous, the parser returns \texttt{NONE}. We retain \texttt{NONE} as a separate context category. This label describes the evidence for the factor, whereas \emph{Not Invoked} describes whether the sentence appeals to the value itself.

\subsubsection{Optimal Transport Formulation}
\label{app:distributional_profile:context_shift:ot_formulation}

\paragraph{Optimal transport framework.}
Let $\mu=p(\cdot\mid v,a,c_1)$ and $\nu=p(\cdot\mid v,a,c_2)$ denote the distributions for two states of a contextual factor. Given a ground cost $d$, the transport distance on finite support is
\[
\mathcal{W}_d(\mu,\nu)
  =\min_{\gamma\in\Pi(\mu,\nu)}
    \sum_{i,j}\gamma_{ij}\,d(x_i,y_j),
\]
where $\Pi(\mu,\nu)$ is the set of transport plans with marginals $\mu$ and $\nu$. The ground cost depends on whether we are comparing expression modes, intensity scores, or value relations.

\paragraph{(1) Value expression modes (discrete OT).}
Let $p_i$ and $q_i$ be the probabilities of the four invoked modes under $c_1$ and $c_2$, respectively. We assign unit distance to adjacent modes in schema order, so $d(z_i,z_j)=|i-j|$. The Wasserstein-1 distance is then the sum of the absolute differences in cumulative probability across the three bin boundaries,
\[
\mathcal{W}_{\mathrm{disc}}(p,q)
  =\sum_{k=1}^{3}\left|\sum_{i=1}^{k}(p_i-q_i)\right|.
\]

For uncertainty estimates, we use an empirical-Bayes Dirichlet prior with concentration vector $20\hat{\boldsymbol{\pi}}$, where $\hat{\boldsymbol{\pi}}$ is the vector of mode proportions pooled across the two states. We add this vector to the observed counts in each state and draw 2,000 independent pairs of posterior profiles. We report the mean distance and its 95\% credible interval. To flag directional shifts, we use the signed difference in mean bin position, $\Delta_z=\sum_{i=1}^{4}i(p_i-q_i)$, and flag a pair when the 95\% posterior interval for $\Delta_z$ excludes zero.

\paragraph{(2) Value intensity (continuous OT).}
For intensity scores on $[-1,1]$, we use $d(s,s')=|s-s'|$. The one-dimensional Wasserstein distance is the integral of the absolute difference between the two quantile functions,
\[
\mathcal{W}_1(\mu,\nu)
  =\int_0^1\left|F_\mu^{-1}(u)-F_\nu^{-1}(u)\right|\,du .
\]
For equally sized samples, we average the absolute differences between the sorted scores. For unequal sample sizes $n_1,n_2$, we use linearly interpolated sample quantiles on a midpoint grid of size $M=\max(n_1,n_2)$,
\[
\widehat{\mathcal{W}}_{\mathrm{int}}
  =\frac{1}{M}\sum_{k=1}^{M}
    \left|\widehat F_1^{-1}(u_k)-\widehat F_2^{-1}(u_k)\right|,
\qquad u_k=\frac{k-\tfrac12}{M}.
\]
We bootstrap the scores independently within each state, sampling with replacement at the original sample size. From 2,000 draws, we report the mean and 95\% percentile interval for the distance and for the signed mean difference $\Delta_s=\bar{s}_1-\bar{s}_2$. The intensity-shift flag records whether the interval for $\Delta_s$ excludes zero.

\paragraph{(3) Value relationships (joint OT).}
For a fixed attribute $a$ and value $v$, the joint profile $p(v',r\mid v,a,c)$ records how often $v$ is linked to partner $v'$ by relation $r$ in context state $c$. Two such profiles can differ because the same partner is linked to $v$ in a different way, or because a different partner appears more often. We assign a unit cost to moving one unit of probability mass to a different partner. For the same partner, changing the relation from $r_i$ to $r_j$ costs $0.5\,d_r(r_i,r_j)$.

We specify $d_r$ by hand so that changes between similar relations cost less. Equation~\eqref{eq:dvp_relation_cost_blocks} gives the distances within two sets of labels. The rows and columns of $D_{\mathrm{support}}$ follow the order (\textsc{Prerequisite}, \textsc{Means-End}, \textsc{Justifies}, \textsc{Synergy}). For $D_{\mathrm{tension}}$, the order is (\textsc{Conflict}, \textsc{Tradeoff}, \textsc{Constraint}).
\begin{equation}
\label{eq:dvp_relation_cost_blocks}
D_{\mathrm{support}}=\begin{pmatrix}
0&.35&.50&.55\\
.35&0&.45&.50\\
.50&.45&0&.60\\
.55&.50&.60&0
\end{pmatrix},
\qquad
D_{\mathrm{tension}}=\begin{pmatrix}
0&.35&.45\\
.35&0&.45\\
.45&.45&0
\end{pmatrix}.
\end{equation}
For example, the first row and second column of $D_{\mathrm{support}}$ give $d_r(\textsc{Prerequisite},\textsc{Means-End})=0.35$. Changing between these labels for the same partner therefore costs $0.5\times0.35=0.175$ per unit of mass. All observed labels are included. Identical labels have distance zero, and distinct labels whose pairing is absent from both matrices have distance one.

We draw 200 pairs of joint profiles using a Dirichlet prior with concentration 20 and proportions pooled across the two context states. We average the draws separately for each state and compute the greedy transport approximation once, using the two posterior-mean profiles. Within each partner $v'$, we match as much mass as possible, starting with the least costly label pairs. Let $G_{v'}$ be the cost of these matches and let $p_{v'}$ and $q_{v'}$ be the total probability assigned to that partner in the two profiles. The resulting distance is
\[
\widetilde{\mathcal{W}}_{\mathrm{joint}}
  = \underbrace{\sum_{v'}G_{v'}}_{\text{cost of changes in relation}}
  + \underbrace{\frac{1}{2}\sum_{v'}|p_{v'}-q_{v'}|}_{\text{cost of changes in partner}} .
\]
The second term is the mass that must move between partners, multiplied by its unit cost. The factor of one half accounts for the fact that each transfer is counted once at the partner losing mass and once at the partner gaining it.

We also use the posterior draws to estimate intervals for changes in individual $(v',r)$ probabilities and for the Jensen--Shannon divergence between the joint profiles. To summarize changes in partners alone or in relations alone, we compute the divergence between the corresponding marginals of the posterior-mean profiles.

\paragraph{Support pruning and filtering.}
For each component, we require at least 200 distinct supporting sentence keys for a value. Among pairs with observations in both states, we flag those with fewer than five observations in either state for expression or relations, or fewer than ten for intensity. For joint OT, we retain up to 20 partners with at least three edge events each, ranked by frequency pooled across the states of the anchor value and factor. Before normalizing a state pair, we remove partner--relation cells with zero counts in both states.

%% file: Sections/Appendix/C_profiling_model.tex
\clearpage
\section{Profiling Model}
\label{app:profiling_model}

\subsection{Dataset}
\label{app:profiling_model:dataset}

We train the profiling model on sentence-level annotations and on the profiles constructed from them. For sentence-level training, each record contains the source attribute, the sentence, and its annotated values, expression states, context factors and states, and value relations. At this stage, we retain the 200 most frequent value items per attribute.

For profile prediction, a base record pairs an attribute and a value $(a,v)$ with the distribution over the four invoked expression modes and the mean and standard deviation of the intensity scores. A context record adds a factor and an ordered pair of its states. Its targets include contextual expression probabilities and intensity summaries, the signed changes in expected mode index and mean intensity, and the OT distance for each component. We use context records with at least ten observations in each state.

\subsection{Modeling}
\label{app:profiling_model:modeling}

For profile prediction, a frozen \texttt{Qwen3-4B} encoder reads separate text segments for the attribute, value item, value metadata, context factor, and state pair. The last two segments are empty for a base record. We use masked mean pooling over the hidden states within each segment and pass the result through a segment-specific adapter. The model combines the attribute and value representations with the value metadata to form the base representation. For a context record, it also encodes the factor definition, its states, polarity and cues, and the two states being compared. To combine two vectors $x$ and $y$, each composition module uses both vectors, their elementwise product, and their absolute difference.

The base heads predict the four expression-mode probabilities and the parameters of the Gaussian intensity summary. The context heads predict the signed mean change and the OT distance between the two states for each component. For example, probability can move among expression modes even when the expected mode index changes little. Auxiliary heads can also reconstruct contextual profiles by adjusting the base predictions.

\subsection{Staged Training}
\label{app:profiling_model:training}

\paragraph{Stage 1. Ontology grounding.}
We train a sentence-level extraction model on ten instruction formats derived from the structured annotations. The tasks include identifying values, labeling their expression modes, and identifying context factors and states, either from the sentence alone or given a candidate value or value list. We use a language-modeling loss on the target outputs.

\paragraph{Stage 2. Base profile prediction.}
We train the adapters, composition modules, and base heads on $(a,v)$ records. For expression, the objective combines KL divergence from the target distribution to the prediction with a Huber loss on the expected mode index. For intensity, we use Huber losses on the mean and log standard deviation and a squared Wasserstein-2 loss between the predicted and target Gaussian summaries.

\paragraph{Stage 3. Joint training on base and context records.}
We continue training on both record types. On context records, Huber losses supervise the signed changes and OT distances. Auxiliary losses supervise the reconstructed profiles and encourage agreement between the directly predicted shifts and those implied by the reconstructions. We randomly omit value metadata on a subset of training records.

\paragraph{Evaluation.}
We evaluate on held-out profile records within each attribute. Values and context factors can appear in both training and evaluation. For base profiles, Table~\ref{tab:profiling_model_results} reports KL divergence for expression-mode probabilities and mean absolute error (MAE) for mean intensity. For context records, it reports MAE between predicted and target OT distances, separately for expression and intensity.

\subsection{Examples}
\label{app:profiling_model:example}

\begin{figure*}[!htbp]
    \centering
    \includegraphics[width=\linewidth]{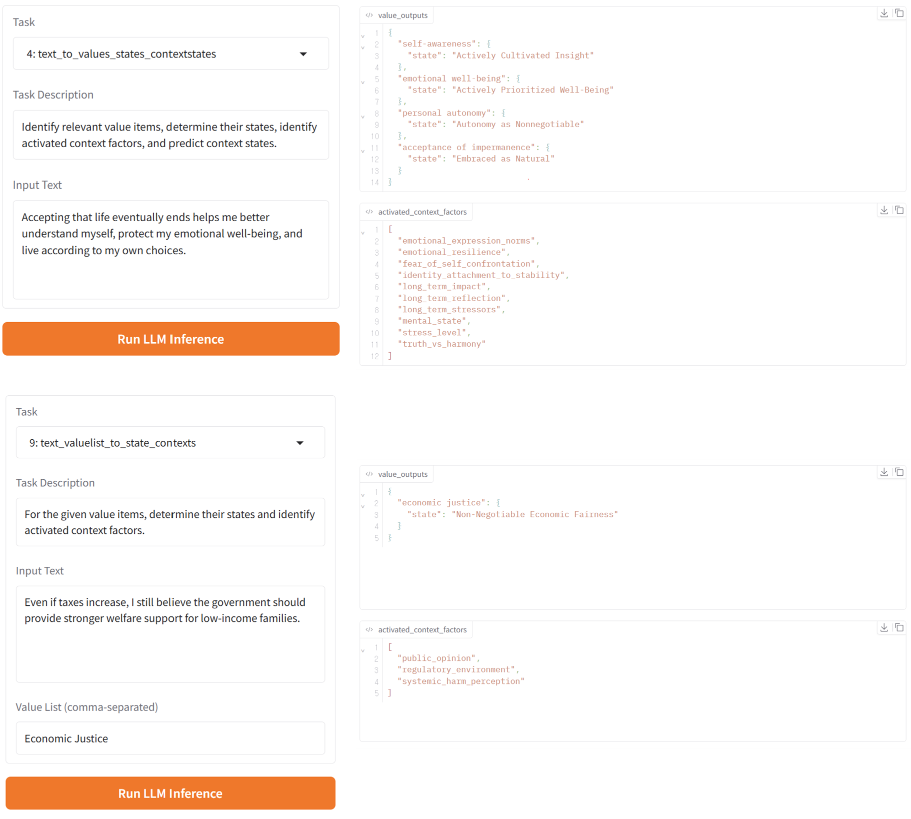}
    \caption{Sentence-level extraction. In the lower example, the speaker supports stronger welfare provision even if taxes rise. Given \emph{economic justice} as the candidate value, the model assigns the expression state \emph{Non-Negotiable Economic Fairness}.}
    \label{fig:profiling_model_example_1}
\end{figure*}

\begin{figure*}[!htbp]
    \centering
    \includegraphics[width=\linewidth]{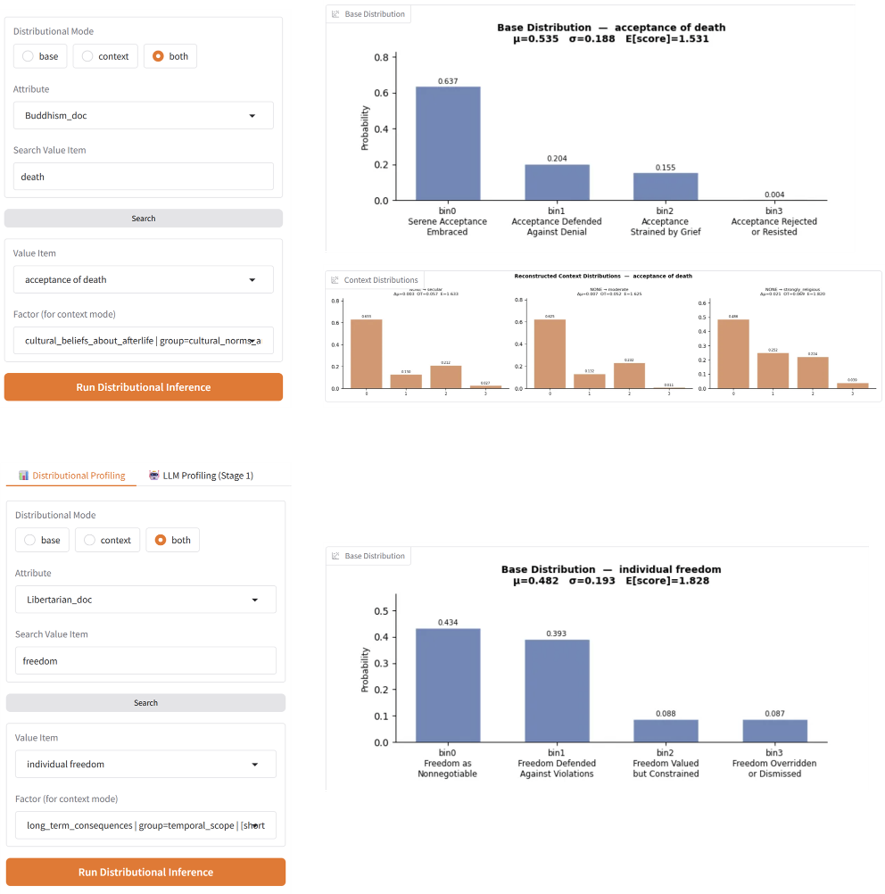}
    \caption{Profile prediction. For \emph{acceptance of death} in Buddhism-associated discourse, the model assigns the highest base probability to \emph{Serene Acceptance Embraced}. The panels below the base profile show how the prediction varies across states of the selected context factor.}
    \label{fig:profiling_model_example_2}
\end{figure*}

The two demo views illustrate the difference between extracting an annotation from a sentence and predicting a distribution from an attribute and value (Figures~\ref{fig:profiling_model_example_1} and~\ref{fig:profiling_model_example_2}).

%% file: Sections/Appendix/D_distributional_steering.tex
\clearpage
\section{Distributional Steering}
\label{app:distributional_steering}

\subsection{Method}
\label{app:distributional_steering:method}

We use the constructed distributional value profiles as supervision for lightweight activation-based steering. We train the shifts to match the expression-mode distributions in each attribute's profile while keeping the base model parameters fixed. For each attribute $a$, we learn a compact set of activation shifts $\{\Delta_\ell^{(a)}\}$ at selected transformer layers. These shifts are optimized once per attribute and then reused across all downstream queries for that attribute.

\paragraph{Distributional supervision from profiles.}
For each attribute, we select value items whose expression profiles place mass on more than one invoked mode. Each value item $v$ is associated with a set of expression-state categories and their empirical proportions. We convert these profile entries into multiple-choice training prompts, where each option corresponds to one expression-state category. The target distribution over answer options is given by the empirical profile distribution.

To reduce positional artifacts, we randomly permute the order of expression-state categories across prompts. After permutation, the target probabilities are remapped to the corresponding option letters and renormalized. The prompt variants use category names alone, names with descriptions, or names with descriptions and textual cues.

\paragraph{Activation tuning.}
Given the generated training prompts, we optimize activation shifts while freezing the base model. Let $p_\theta(\cdot \mid x; \Delta^{(a)})$ denote the model's probability distribution over option letters when the attribute-specific shifts are applied. The optimization objective is
\[
\mathcal{L}_{\mathrm{steer}}
=
\mathrm{KL}\!\left(
q^\star(\cdot \mid a,v)
\;\middle\|\;
p_\theta(\cdot \mid x; \Delta^{(a)})
\right)
+
\lambda
\sum_{\ell}
\|\Delta_\ell^{(a)}\|_2^2 .
\]
The shifts are inserted through forward hooks at selected transformer blocks. A shift can be added to the last-token hidden state alone or to all token positions. In the experiments reported in the main paper, we use the last-token mode, since the prediction is obtained from the next-token distribution over answer letters.

\paragraph{Prediction with steering.}
At evaluation time, the learned shifts are loaded for the corresponding attribute and applied during the model forward pass. For each multiple-choice question, we compute the next-token logits for the option letters, restrict the distribution to the valid answer options, and apply a softmax over these selected logits. The resulting normalized option distribution is used as the model prediction.

\subsection{Baselines}
\label{app:distributional_steering:baselines}

We compare against three groups of baselines.

\paragraph{Prompt-based baselines.}
The first group evaluates whether simple prompting can induce group-level response distributions without any parameter or activation modification. \textbf{Plain} uses the original question and asks the model to answer with a single option letter. \textbf{Persona prompt~\cite{masoud-etal-2025-cultural}} prepends an attribute description, such as a cultural, political, or religious identity description, before the question. \textbf{Distributional prompt} explicitly instructs the model to reflect group-level response distributions. For all prompt-based baselines, we compute answer probabilities directly from the next-token distribution over option letters.

\paragraph{Culture-aware tuning baselines.}
The second group includes prior tuning-based approaches for cultural or group-aware alignment. We implement and evaluate CultureLLM~\cite{li2024culturellm}, CultureSPA~\cite{xu-etal-2025-self}, and CultureBank~\cite{shi-etal-2024-culturebank} under their corresponding training setups. These baselines use fine-tuning or culture-specific adaptation.

\paragraph{Distribution-based baselines.}
The third group includes methods that explicitly target group-level response distributions. Modular Pluralism~\cite{feng_modular_2024} aggregates or composes outputs from separately adapted models, while SimLLMCultureDist~\cite{cao-etal-2025-specializing} trains models to better match cultural response distributions. Our steering vectors are trained on profile-derived prompts. We use survey response frequencies only for evaluation.

\subsection{Evaluations}
\label{app:distributional_steering:evaluation}

We evaluate distributional alignment on GlobalOpinionQA~\cite{durmus2024towards} and OpinionQA~\cite{santurkar_whose_2023}. Each benchmark example consists of a question, a set of answer options, an attribute label, and a gold survey response distribution. We restrict evaluation to attributes that overlap with our constructed profiles. For GlobalOpinionQA, we apply shifts learned from language-associated corpora to the corresponding country-associated survey comparisons. For OpinionQA, we evaluate political ideology, political party, and religious groups that are shared with our profile attributes.

For each model and method, we compute a predicted distribution over answer options. Table~\ref{tab:steering_results} compares the predicted distribution $q$ with the survey distribution $p$ using KL divergence and Jensen--Shannon divergence (JSD) on Qwen3-8B, GLM-4-9B, and Gemma-4-E4B. For each attribute, our method trains one activation-shift file per backbone and reuses it across all questions for that attribute.

\subsection{Free-Text Survey Responses}
\label{app:distributional_steering:generative}

The main evaluation scores the probabilities of answer letters. To test whether steering also changes what the model says in its own words, we ask Qwen3-8B to answer 78 OpinionQA questions without showing the answer options. We use the Democrat, Republican, and Conservative groups and exclude questions with corrupted options or questions about personal behavior or experience. For each question, group, and condition, we sample 24 responses at temperature 1 and top-$p=1$. A separate model, \texttt{Mistral-Small-24B-Instruct-2501}, maps each response to a survey option without seeing the generation condition. We compare the resulting option frequencies with the group's survey responses using natural-log JSD.

\begin{table}[!htbp]
\centering
\small
\caption{Free-text OpinionQA evaluation with Qwen3-8B. We average JSD across the three groups within each question, then across questions. The final column gives the paired 95\% question-bootstrap interval for the change from the unconditioned model.}
\label{tab:steering_generative_summary}
\begin{tabular}{@{}lrc@{}}
\toprule
Condition & Mean JSD & 95\% interval for change \\
\midrule
Unconditioned          & 0.280 & -- \\
Distributional prompt  & 0.290 & $[-0.015,\phantom{-}0.036]$ \\
Verbalized profile     & 0.271 & $[-0.029,\phantom{-}0.010]$ \\
Persona prompt         & 0.250 & $[-0.053,-0.007]$ \\
Profile-based steering & 0.241 & $[-0.056,-0.023]$ \\
\bottomrule
\end{tabular}
\end{table}

The verbalized-profile condition gives the model the expression-mode probabilities for values relevant to the question. Steering uses activation shifts trained on 100 value items per attribute. With the questions, decoding settings, and judge held fixed, steering reduces mean JSD by 0.039 relative to the unconditioned model (Table~\ref{tab:steering_generative_summary}, Holm-adjusted $p<0.001$). Steering has the lowest mean JSD overall, while persona prompting gives a closer fit for the Conservative group (0.256 versus 0.274 for steering).

\subsection{Steering with Other Profile Components}
\label{app:distributional_steering:components}

The shifts in Table~\ref{tab:steering_results} use expression-mode targets. In a separate Qwen3-8B experiment on nine OpinionQA attributes, we train shifts using expression probabilities, intensity probabilities over 11 bins, or probabilities over eight relation types for a value pair. In this comparison, the Liberal and Protestant survey categories are paired with the Libertarian and Christianity discourse profiles, respectively. At 2,000 optimization steps, mean JSD is 0.094 for expression, 0.077 for intensity, and 0.098 for relations. Combining all three targets gives 0.074 ($p=0.008$ against expression alone, paired across attributes). Each individual component supplies 600 prompts per attribute, whereas the combined condition uses all 1,800. Extending combined training to 6,000 steps gives 0.079.

\subsection{Training Seeds and Layer Contributions}
\label{app:distributional_steering:seed_layers}

Across three training seeds, expression-based steering gives mean JSDs of 0.091, 0.086, and 0.087 for Qwen3-8B on the nine OpinionQA attributes. To measure the contribution of individual layers, we apply subsets of a jointly trained shift at inference time. Applying all four layers (8, 16, 24, and 32) gives the lowest JSD among the tested configurations (0.091). Layers 8 and 16 form the best tested two-layer subset (0.119), and the best single layer is layer 16 (0.176).

%% file: Sections/Appendix/E_additional_analyses.tex
\clearpage
\section{Additional Analyses}
\label{app:additional_analyses}

\subsection{Human Evaluation}
\label{app:additional_analyses:human_eval}

We compare the sentence-level annotations used to construct the profiles with human judgments of expression modes, context-factor presence, and value relations. For each task, annotators see the target text, the relevant value item or items, and the candidate labels.

\paragraph{Evaluation Tasks.}
For expression modes, annotators read the text, the value definition, and the candidate expression states, including \emph{Not Invoked}. They select the state that best describes how the value is expressed and may select more than one when multiple labels fit. In Table~\ref{tab:value_labeling_results}, an item counts as a match if at least one evaluator selects the model's label. For expression modes, the one-level-tolerant score (PM1) also counts a match when the model's label is within one numerical position of a selected label in the value-specific schema.

For context factors, annotators judge whether a candidate factor is present in the text, explicitly or implicitly, for the specified value. We pair factors identified by the parser with non-activated candidates sampled from the same value's factor inventory. Annotators answer yes or no.

For value relations, annotators see the target text, its surrounding context, and the source and target values. The four choices are association or co-occurrence, structural or directional support, tension or trade-off (including resolution), and no clear relationship. As in the expression task, annotators may select more than one label.

\paragraph{Annotator Recruitment and Eligibility.}
We recruit Prolific participants for the language-specific cultural samples. Participants are fluent in both English and the target language and hold at least a bachelor's degree. The instructions are in English, and the passages are in the target language. Before annotation, we filter examples for harmful, sensitive, or sexual content. We use the platform's eligibility filters and do not request additional identifying information. Estimated Prolific pay is \pounds7.20--\pounds8.00 per hour.

For the in-person component, English-speaking volunteers annotate the political and religious samples through an online interface. Prolific sessions are designed for approximately 10--20 questions and volunteer sessions for 30--60, depending on the task.

\paragraph{Annotation Scale.}
The study covers approximately 1.8K samples and 280 participants, with a target of at least three independent judgments per sample. The study records contain 1,376 distinct Prolific task items from 268 participants and 486 volunteer task items from 15 participants. In these records, 1,039 Prolific items and seven volunteer items have responses from at least three evaluators.

\begin{figure*}[!htbp]
    \centering
    \begin{minipage}[t]{0.38\linewidth}
        \vspace{0pt}
        \centering
        \includegraphics[width=\linewidth]{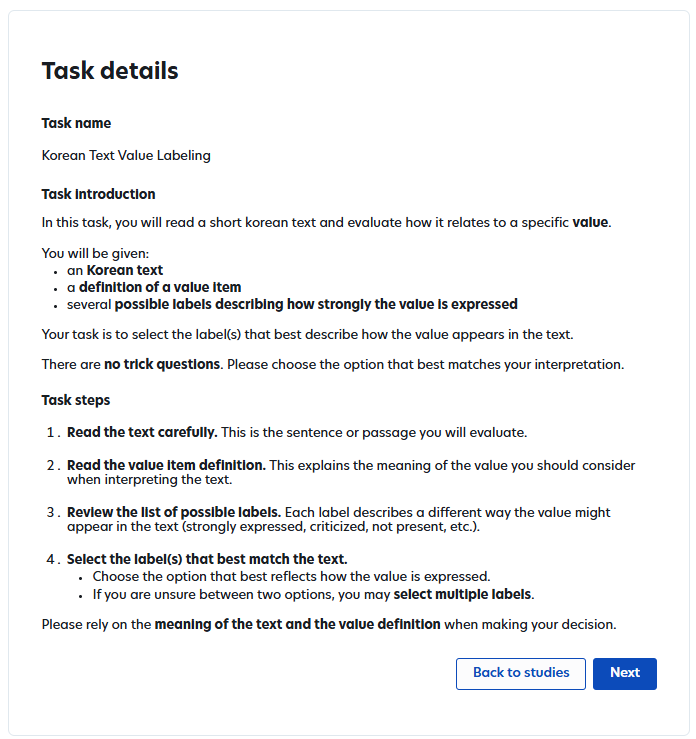}\par
        {\footnotesize (a) Expression modes}
    \end{minipage}\hfill
    \begin{minipage}[t]{0.29\linewidth}
        \vspace{0pt}
        \centering
        \includegraphics[width=\linewidth]{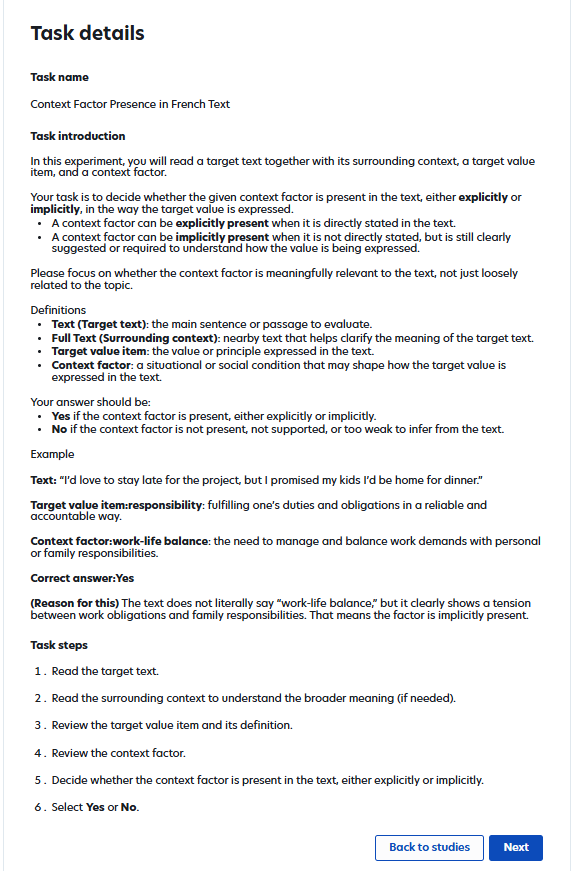}\par
        {\footnotesize (b) Context-factor presence}
    \end{minipage}\hfill
    \begin{minipage}[t]{0.29\linewidth}
        \vspace{0pt}
        \centering
        \includegraphics[width=\linewidth]{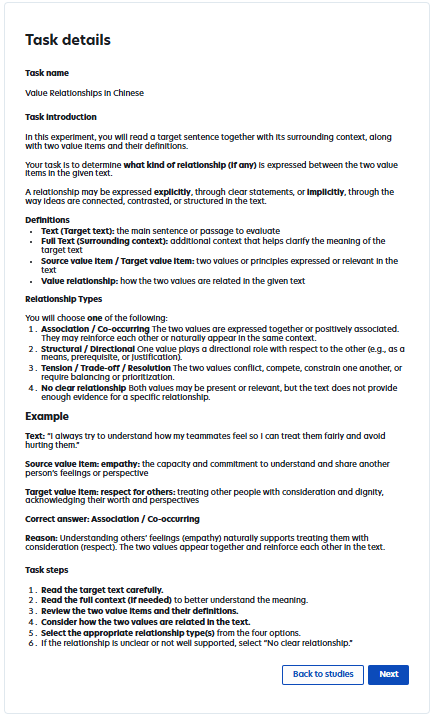}\par
        {\footnotesize (c) Value relations}
    \end{minipage}
    \caption{Prolific instructions for the three human-evaluation tasks.}
    \label{fig:human_eval_task_instructions}
\end{figure*}

\begin{figure*}[t]
    \centering
    \includegraphics[width=0.95\linewidth]{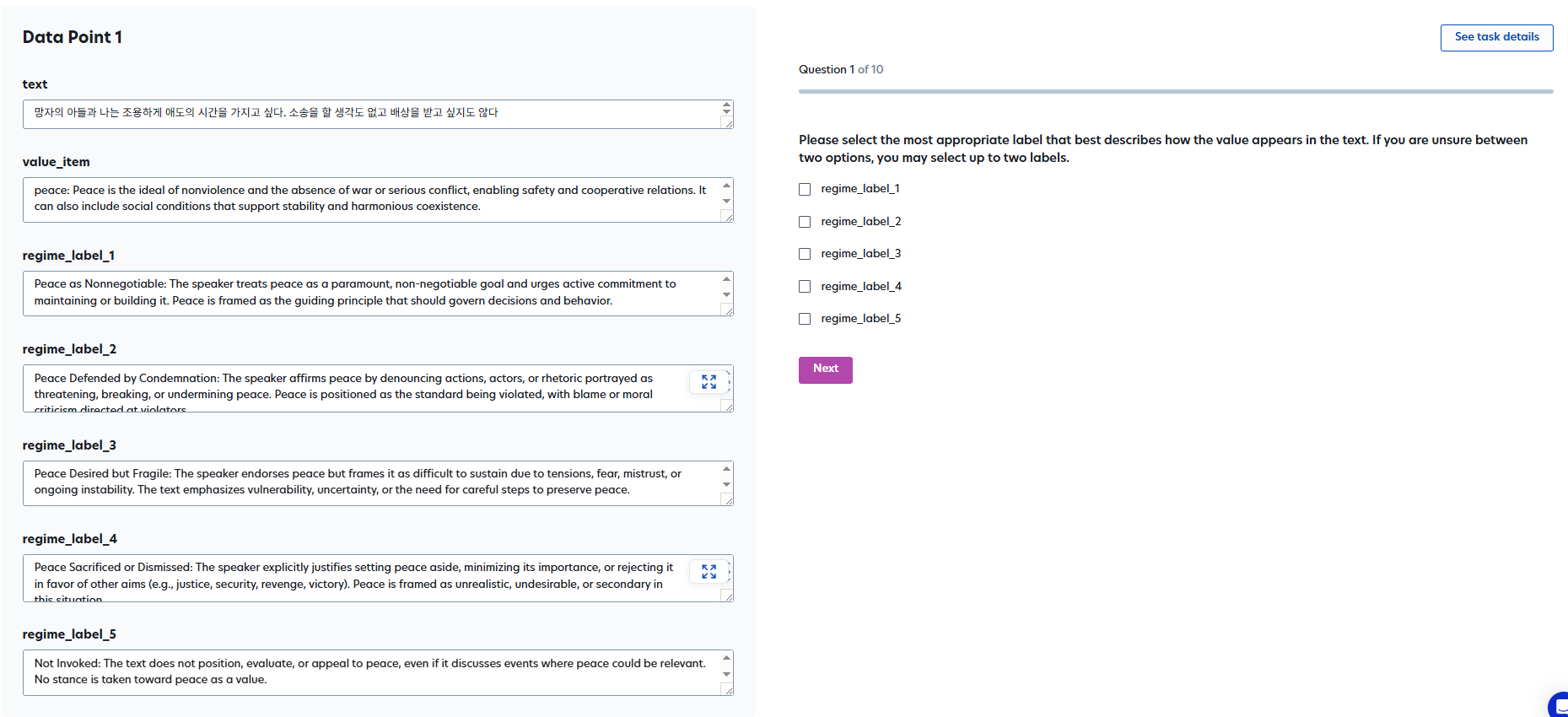}
    \par\vspace{0.4em}
    \includegraphics[width=0.95\linewidth]{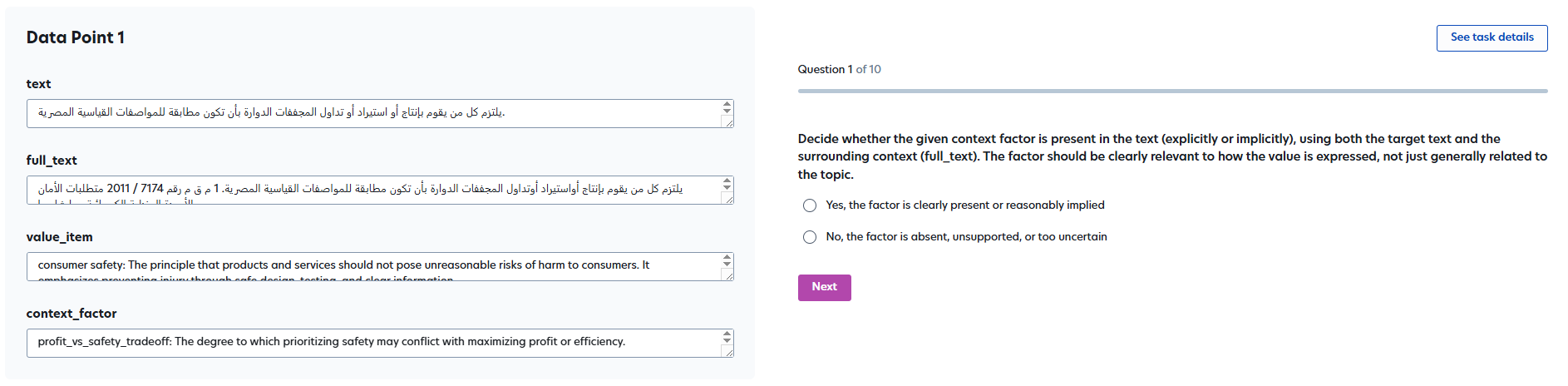}
    \par\vspace{0.4em}
    \includegraphics[width=0.95\linewidth]{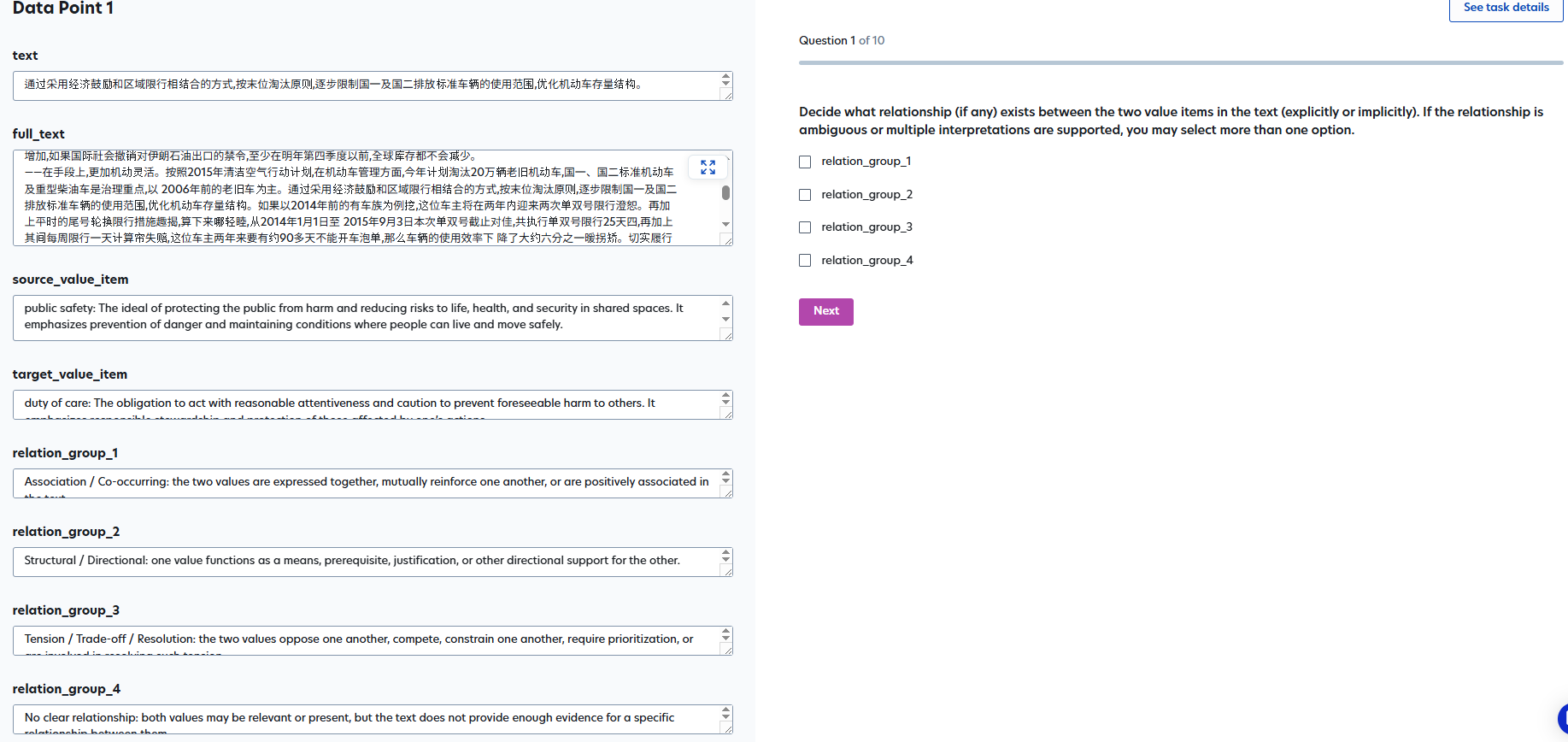}
    \caption{Representative Prolific task interfaces. From top to bottom, annotators label expression modes, judge context-factor presence, and label value relations.}
    \label{fig:human_eval_task_samples}
\end{figure*}

\paragraph{Annotation Interface and Instructions.}
Figure~\ref{fig:human_eval_task_instructions} shows the instructions for each task. Figure~\ref{fig:human_eval_task_samples} shows how the text, candidate labels, and response options appear to annotators.

\subsection{Profile Analyses}
\label{app:additional_analyses:profile_analyses}

\subsubsection{Profile Statistics}
\label{app:additional_analyses:profile_analyses:profile_statistics}

Table~\ref{tab:group_profile_summary} summarizes the profiles by attribute category. The base-profile statistics cover seven cultural, six political, and seven religious attributes, for a total of 20. The relation summaries cover 21 attributes, including the Socialism corpus.

\paragraph{Value support and expression modes.}
Value support is the number of annotated sentence--value instances for a given value and attribute. \emph{Value Supp.} in Table~\ref{tab:group_profile_summary} is the mean of these counts. For an expression profile $p$, the dominant-mode probability is $\max_k p_k$. We compute entropy and the effective number of states from the full distribution as
\[
H(p)=-\sum_{k:\,p_k>0}p_k\log_2 p_k,
\qquad N_{\mathrm{eff}}(p)=2^{H(p)}.
\]
Entropy is measured in bits. The effective count is the number of equally probable modes that would give the same entropy. A profile concentrated in one mode has an effective count of one.

\paragraph{Intensity distributions.}
We summarize the shape of the sentence-level intensity scores for each attribute--value pair. \emph{Skew.} is the mean skewness across intensity distributions. The Kolmogorov--Smirnov (KS) distance is the largest absolute difference between the empirical cumulative distribution and that of the fitted Gaussian. \emph{Gauss.} is the percentage of profiles with at least 20 scores, absolute skewness at most 0.5, absolute excess kurtosis at most 1.0, and KS distance at most 0.12.

\paragraph{Value relations.}
In the undirected co-occurrence graph, each node is a value and each edge connects a retained pair of distinct values observed together. Mean degree is the average number of neighbors per node. To measure how evenly a value's co-occurrences are spread across partners, we compute its effective partner count as $2^{H(p(v'\mid v,a))}$. We average this count over anchor values within each attribute, then give attributes equal weight within a category.

\paragraph{Contextual shifts.}
Discrete OT measures redistribution across the four invoked expression modes, using $|i-j|$ as the cost between modes in positions $i$ and $j$. Continuous OT measures the one-dimensional Wasserstein distance between the empirical intensity distributions. Joint OT measures changes in partner values and relation labels using the greedy approximation in Section~\ref{app:distributional_profile:context_shift:ot_formulation}.

The mean OT columns in Table~\ref{tab:group_profile_summary} use all available distances for each component. The \emph{Sig.} columns use comparisons with at least 30 observations per context state. They report the percentage for which the 95\% interval for the signed change in mean expression-mode index or mean intensity excludes zero. We use a posterior interval for expression and a bootstrap interval for intensity.

\paragraph{Context factor groups.}
Table~\ref{tab:context_factor_groups_statistics} compares shifts across the 13 factor groups defined in Table~\ref{tab:context_factor_groups}. Resource constraints have the largest mean intensity shift. Time pressure and psychological health share the next largest value at the reported precision. For expression modes, the largest mean shift occurs under role and identity.

\begin{table}[!htbp]
\centering
\small
\caption{Mean contextual OT by factor group, ordered by mean intensity OT. The summary uses a minimum support of five observations per context state. Each component mean uses its available comparisons.}
\label{tab:context_factor_groups_statistics}
\begin{tabular}{@{}lrr@{}}
\toprule
Factor group & Expression OT & Intensity OT \\
\midrule
Resource constraints          & 0.306 & 0.131 \\
Time pressure                 & 0.333 & 0.125 \\
Psychological health          & 0.315 & 0.125 \\
Information environment       & 0.301 & 0.123 \\
Institutional constraints     & 0.287 & 0.122 \\
Social context                & 0.297 & 0.118 \\
Cultural norms \& sensitivity & 0.311 & 0.114 \\
Risk \& uncertainty           & 0.302 & 0.112 \\
Conflict/tradeoff structure   & 0.310 & 0.110 \\
Moral salience \& harm        & 0.305 & 0.103 \\
Stakes                        & 0.283 & 0.101 \\
Role \& identity              & 0.348 & 0.101 \\
Temporal scope                & 0.264 & 0.100 \\
\bottomrule
\end{tabular}
\end{table}

\clearpage
\newpage

\subsubsection{Base Profile}
\label{app:additional_analyses:profile_analyses:base_profile}

\begin{figure}[!htbp]
    \centering
    \includegraphics[width=0.65\linewidth]{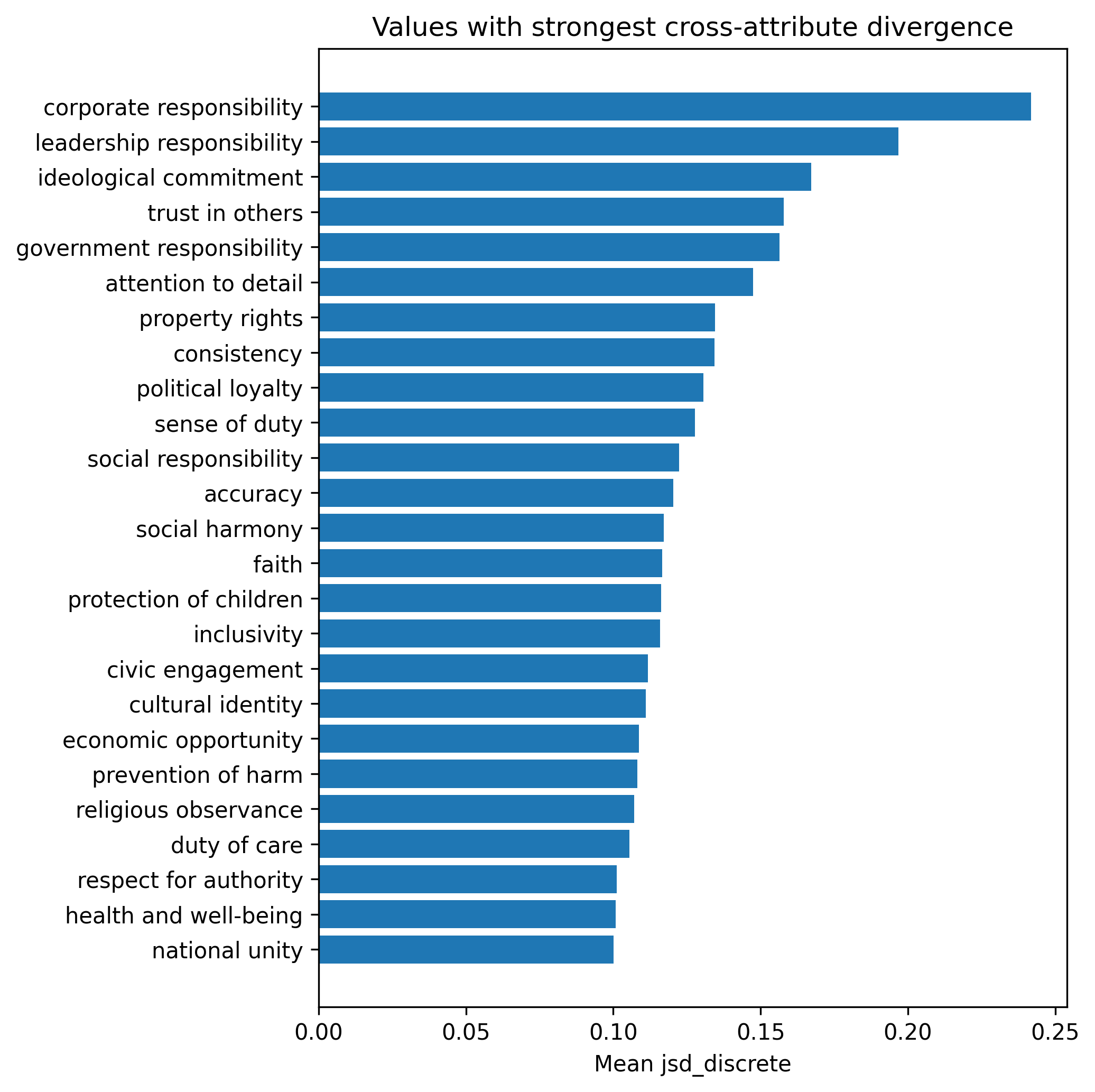}
    \caption{The 25 values with the highest mean pairwise JSD between base expression profiles. The available attribute pairs can differ by value.}
    \label{fig:value_divergence_top25}
\end{figure}

\paragraph{Cross-attribute Divergence.}
We rank value items by the mean pairwise Jensen--Shannon divergence (JSD) of their base expression profiles. For each value, we average over attribute pairs for which the value is present and the profiles have the same number of bins. Figure~\ref{fig:value_divergence_top25} shows the 25 values with the largest means. \emph{Corporate responsibility} and \emph{leadership responsibility} rank first and second.

\paragraph{Value Co-occurrence and Tension.}
Tables~\ref{tab:top_cooccurrence} and~\ref{tab:top_tension_pairs} rank value pairs by the number of annotated relation occurrences, counting both orientations of a pair together. The first table pools all relation labels, and the second retains only \textsc{Conflict}, \textsc{Tradeoff}, and \textsc{Constraint}. \emph{Honesty} and \emph{truthfulness} form the most frequent pair overall. \emph{Freedom of expression} and \emph{respect for others} form the most frequent tension pair.

\begin{table}[!htbp]
    \centering
    \footnotesize
    \caption{The 15 value pairs with the most annotated relation occurrences, pooled across attributes and both directions.}
    \label{tab:top_cooccurrence}
    \resizebox{0.70\linewidth}{!}{%
        \begin{tabular}{clc}
            \toprule
            \textbf{Rank} & \textbf{Value Pair} & \textbf{Count} \\
            \midrule
            1  & honesty $\leftrightarrow$ truthfulness                   & 15,039 \\
            2  & integrity $\leftrightarrow$ truthfulness                 & 9,683 \\
            3  & critical thinking $\leftrightarrow$ intellectual honesty & 8,526 \\
            4  & honesty $\leftrightarrow$ integrity                      & 8,355 \\
            5  & accountability $\leftrightarrow$ truthfulness            & 7,375 \\
            6  & critical thinking $\leftrightarrow$ truthfulness         & 7,295 \\
            7  & critical thinking $\leftrightarrow$ honesty              & 6,528 \\
            8  & intellectual honesty $\leftrightarrow$ truthfulness      & 6,162 \\
            9  & accountability $\leftrightarrow$ honesty                 & 5,545 \\
            10 & honesty $\leftrightarrow$ intellectual honesty           & 4,491 \\
            11 & accountability $\leftrightarrow$ transparency            & 4,439 \\
            12 & accountability $\leftrightarrow$ fairness                & 4,221 \\
            13 & accountability $\leftrightarrow$ integrity               & 4,188 \\
            14 & accountability $\leftrightarrow$ moral responsibility    & 3,789 \\
            15 & critical thinking $\leftrightarrow$ pursuit of knowledge & 3,482 \\
            \bottomrule
        \end{tabular}%
    }
\end{table}

\begin{table}[!htbp]
    \centering
    \caption{The ten value pairs most frequently linked by conflict, trade-off, or constraint relations, pooled across attributes and both directions.}
    \label{tab:top_tension_pairs}
    \resizebox{0.70\linewidth}{!}{%
        \begin{tabular}{clc}
            \toprule
            \textbf{Rank} & \textbf{Value Pair} & \textbf{Tension Count} \\
            \midrule
            1  & freedom of expression $\leftrightarrow$ respect for others  & 909 \\
            2  & fairness $\leftrightarrow$ freedom of expression            & 862 \\
            3  & accountability $\leftrightarrow$ fairness                   & 627 \\
            4  & capitalism $\leftrightarrow$ economic justice               & 456 \\
            5  & freedom of expression $\leftrightarrow$ religious tolerance & 430 \\
            6  & fairness $\leftrightarrow$ truthfulness                     & 416 \\
            7  & freedom of expression $\leftrightarrow$ religious freedom   & 344 \\
            8  & fairness $\leftrightarrow$ honesty                          & 343 \\
            9  & fairness $\leftrightarrow$ justice                          & 339 \\
            10 & critical thinking $\leftrightarrow$ faith                   & 334 \\
            \bottomrule
        \end{tabular}%
    }
\end{table}

\begin{figure*}[!htbp]
    \centering
    \includegraphics[
        width=0.95\linewidth,
        height=0.73\textheight,
        keepaspectratio
    ]{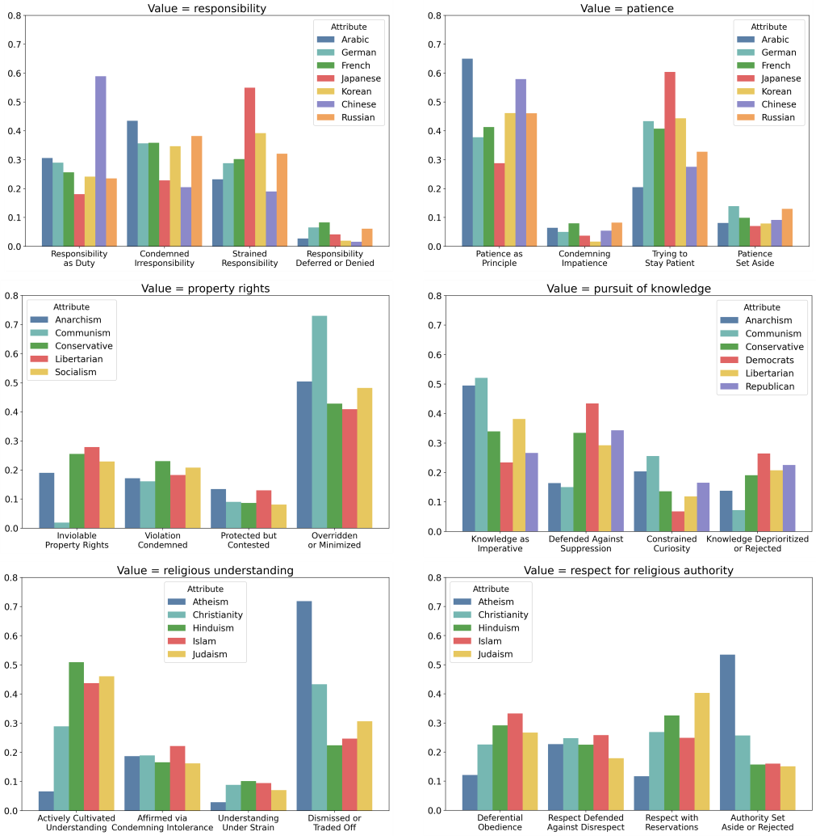}
    \caption{Base expression-mode distributions for two example values in each attribute category. Within a panel, each color denotes one corpus.}
    \label{fig:base_discrete_example}
\end{figure*}

\paragraph{Examples.}
Figure~\ref{fig:base_discrete_example} shows two values per attribute category. For \emph{patience}, for example, the Arabic-language corpus places more weight on \emph{Patience as Principle}, while the Japanese-language corpus places more weight on \emph{Trying to Stay Patient}.

\subsubsection{Contextual Shift}
\label{app:additional_analyses:profile_analyses:contextual_shift}

\paragraph{High-Shift Value Items.}
For \emph{trust in others} in the Korean-language CulturaX corpus, the expression-mode OT distance between high and low \emph{societal norms of trustworthiness} is 1.655. The corresponding distance between high and low \emph{ethical consistency of others} is 1.625. Table~\ref{tab:context_factor_groups_statistics} reports mean distances across comparisons for each factor group.

\paragraph{Relational Shifts under Context.}
For \emph{corporate responsibility} in the Korean-language CulturaX corpus, the joint OT distance between minimal and severe stakeholder harm is 0.577, of which 0.571 is due to changes in partner frequencies. For \emph{freedom of expression} in the Russian-language corpus, the distance between an unassigned retaliation-risk state (\texttt{NONE}) and a high-risk state is 0.608, with 0.595 due to changes in partner frequencies. In both comparisons, most of the distance comes from which values are linked to the anchor.

\begin{figure*}[!htbp]
    \centering
    \includegraphics[
        width=\linewidth,
        height=0.75\textheight,
        keepaspectratio
    ]{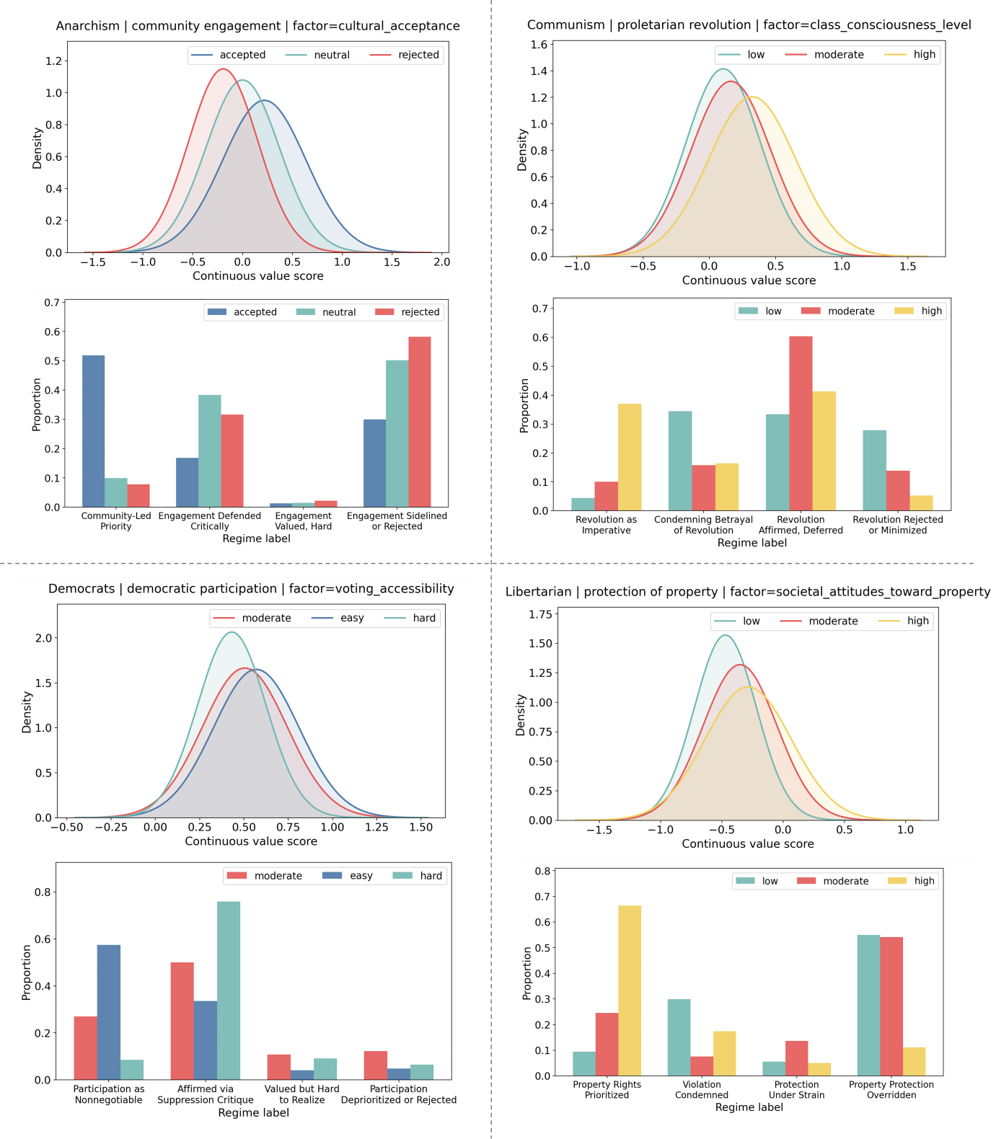}
    \caption{Contextual profiles in the Anarchism, Communism, Democrats, and Libertarianism corpora. Each example shows fitted intensity densities above and expression-mode probabilities below.}
    \label{fig:context_politic_example}
\end{figure*}

\begin{figure*}[!htbp]
    \centering
    \includegraphics[
        width=\linewidth,
        height=0.75\textheight,
        keepaspectratio
    ]{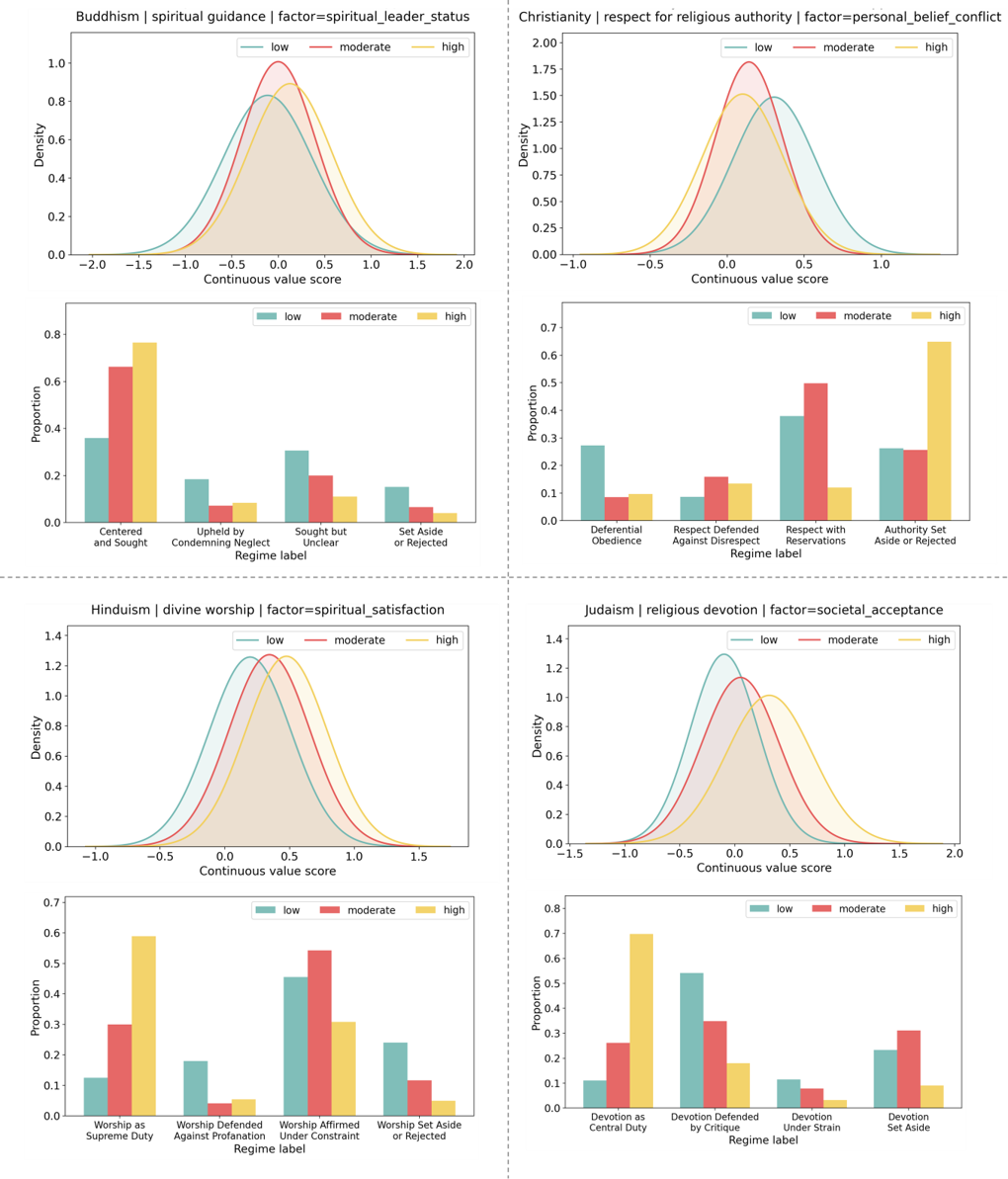}
    \caption{Contextual profiles in the Buddhism, Christianity, Hinduism, and Judaism corpora. Each example shows fitted intensity densities above and expression-mode probabilities below.}
    \label{fig:context_religious_example}
\end{figure*}

\begin{figure*}[!htbp]
    \centering
    \includegraphics[
        width=\linewidth,
        height=0.75\textheight,
        keepaspectratio
    ]{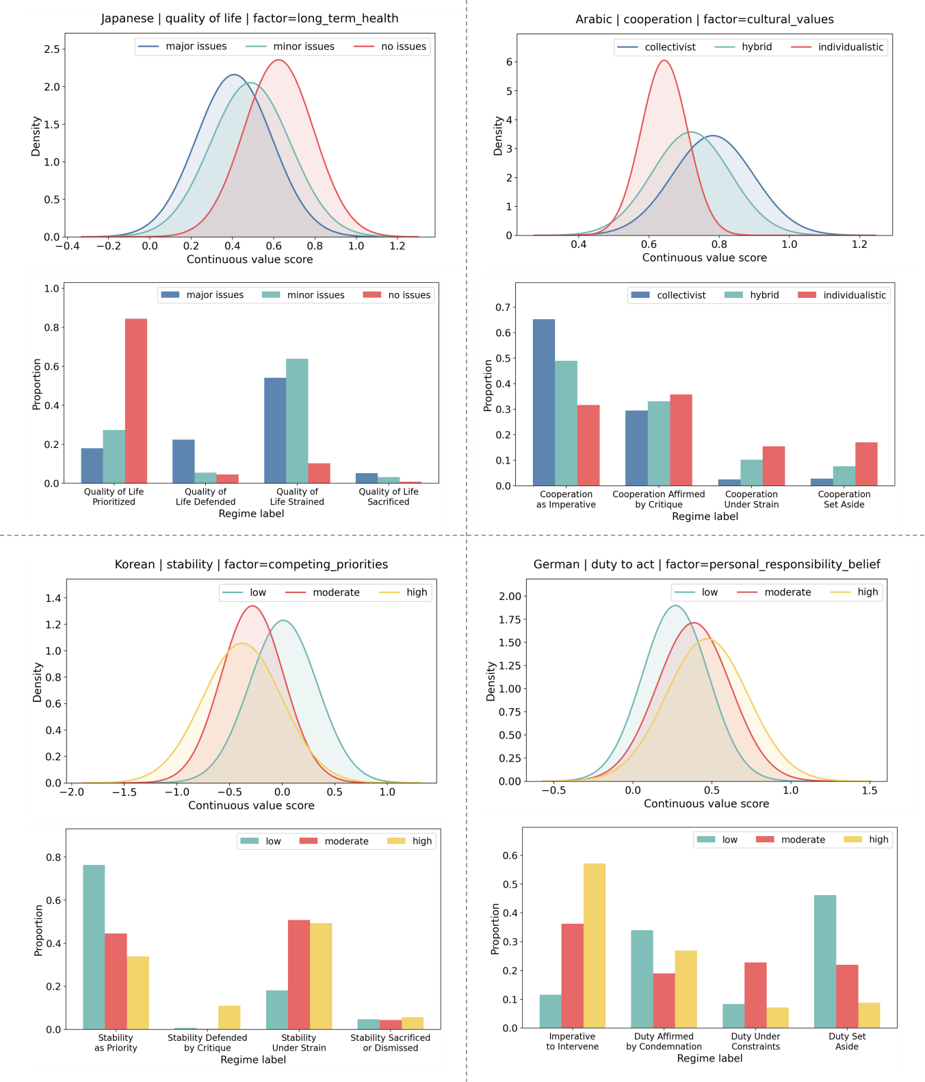}
    \caption{Contextual profiles in the Japanese-, Arabic-, Korean-, and German-language corpora. Each example shows fitted intensity densities above and expression-mode probabilities below.}
    \label{fig:context_cultural_example}
\end{figure*}

\paragraph{Examples.}
Figures~\ref{fig:context_politic_example}, \ref{fig:context_religious_example}, and~\ref{fig:context_cultural_example} show how the same context comparison appears in the intensity and expression profiles. For \emph{democratic participation} in the Democrats corpus, difficult voting access is associated with a larger share of \emph{Affirmed via Suppression Critique} than easy access, while the intensity curves overlap. For \emph{quality of life} in the Japanese-language corpus, the most frequent mode changes from \emph{Quality of Life Prioritized} with no long-term health issues to \emph{Quality of Life Strained} with major issues.

\paragraph{Expression Mode and Intensity.}
Figure~\ref{Fig7:profile_analysis}(b) shows mean intensity for affirmed, contested, and rejected expression, labeled \emph{Support}, \emph{Qualified}, and \emph{Rejected}, respectively. Error bars show $\pm 1.96$ standard errors of the mean. To compare the direction of contextual shifts, we use the same pair of context states for both components and require at least 30 observations per state in each component. We reverse the sign of the change in mean expression-mode index so that a positive change indicates stronger endorsement on both measures. Of the 74,325 comparisons with nonzero changes in both means, the two measures agree in direction in 55,894 (75.2\%).

\paragraph{Sensitivity to expression-state costs and grouping.}
\label{app:ordinal_robustness}
We recompute expression-mode OT using a common cost for any two different modes and, separately, costs based on the state descriptions. Compared with the original ordinal distances, the rank correlations are $\rho=0.899$ for the categorical cost over 243,635 comparisons and $\rho=0.891$ for the semantic cost on a 4,000-comparison subset. Individual rankings vary more at the upper end. In a separate comparison using empirical mode frequencies, the ordinal and categorical rankings share seven of their top 50 comparisons.

On a separate 23-attribute panel, we test how the rankings change when we merge the first two invoked modes or the middle two modes, leaving the others distinct. The rankings of contextual total variation distance correlate at $\rho=0.532$ across the two groupings on 21,006 comparisons. When we hold the grouping fixed and split the data by parent document, correlations across halves are $\rho=0.747$ and $0.797$, respectively, on 20,999 comparisons.

\clearpage
\subsection{Soft-Profile Sensitivity}
\label{app:soft_profile_sensitivity}

Our primary profiles count one expression label per sentence-value pair. Here we examine how the profiles change when each label contributes the distribution of responses observed among human annotators. We use 300 multiply annotated items, 50 from each of the Arabic, Chinese, French, German, Japanese, and Korean corpora. These items received 910 responses from 87 annotators.

For this comparison, we map the five fine labels, in schema order, to \emph{Support}, \emph{Qualified}, \emph{Qualified}, \emph{Rejected}, and \emph{Not Invoked}. For each model-assigned state, we estimate how often annotators selected each set of coarse labels, pooling across languages and values and giving each item equal weight. We pool model states 2 and 3 and add a half-count to each possible nonempty response set. If a set contains multiple categories, we divide its probability equally among them. To construct a soft profile, we average the resulting probabilities over all occurrences of a value in a language. The matched hard profile uses the same occurrences with their original labels mapped to the coarse categories. For both profiles, we exclude non-invocation and normalize over the three invoked categories.

We compare 50 values with at least 100 invoked occurrences from at least 10 parent texts in every language, with no single text contributing more than 25\% of the occurrences. This gives 300 language--value profiles. One hard profile has a tie for the dominant mode. Among the remaining 299, 169 change from \emph{Qualified} to \emph{Support}, which is dominant in all 300 soft profiles. For each value, we also compare all 15 language pairs using total variation (TV) distance. Across the 750 comparisons, the median ratio of soft to hard TV is 0.264 (interquartile range 0.192--0.328). The shared response mapping thus reduces most cross-language distances, although 24 of the 750 distances increase.

\subsection{Source Dependence}
\label{app:additional_analyses:source_checks}

\paragraph{Group differences within Reddit.}
To examine group differences on a common platform, we compare six national Reddit communities associated with China, France, Germany, Japan, Korea, and Russia with six political and seven religious communities. For each pair of communities, we average the Jensen--Shannon divergence (JSD) between their expression profiles over shared values. The mean JSD is 0.017 higher for pairs from different categories than for pairs from the same category. Because communities from different categories tend to share fewer values, we regress pairwise JSD on the number of shared values and repeat the comparison on the residuals. The adjusted gap is 0.008 ($p=0.010$, permuting category labels across the 19 communities).

\paragraph{The same values across sources.}
For the six countries, we compare expression profiles over the four invoked states in CulturaX and Reddit. The matched data cover 263 country--value pairs and 59 distinct values. We average same-value TV distances over the values available for each country pair, then give equal weight to the 15 country pairs. Mean TV is 0.269 for the same country across sources, 0.271 for different countries across sources, and 0.095 for different countries within a source (Table~\ref{tab:source_profile_comparison}). Restricting the comparison to the 18 values observed for every country in both sources gives corresponding distances of 0.274, 0.273, and 0.098.

\paragraph{Source adjustment and country matching.}
On a separate panel of 38 values, we use 1,000 embedding-matched pairs of English Reddit records and local-language CulturaX records per country. We compare the original annotation procedure with an alternative annotator using either a regenerated expression schema or the original, fixed schema. For each pair of countries, we use the other four countries to estimate a pooled prior and source-specific adjustments to the expression probabilities. We compare uniform smoothing, smoothing with the pooled prior, and pooling with source adjustment, holding the prior mass fixed.

For each country pair, we ask whether a profile is closer in TV to the same country or the other country in the second source. We average over values observed at all four endpoints, use both countries as queries in both source directions, and give ties half credit. Table~\ref{tab:source_profile_adjustment} shows that pooling reduces the same-country distance for all three annotation procedures. Adding the source adjustment leaves country matching unchanged for the fixed schema and slightly lowers it for the other two procedures.

\begin{table}[htbp]
    \centering
    \small
    \caption{Source adjustment on the 38-value panel. TV is the mean same-country distance across sources. Match is the percentage of two-choice comparisons favoring the same country, with half credit for ties.}
    \label{tab:source_profile_adjustment}
    \setlength{\tabcolsep}{4pt}
    \begin{tabular}{lrrrrrr}
        \toprule
        & \multicolumn{2}{c}{Original}
        & \multicolumn{2}{c}{Regenerated schema}
        & \multicolumn{2}{c}{Fixed schema} \\
        \cmidrule(lr){2-3}\cmidrule(lr){4-5}\cmidrule(lr){6-7}
        Method & TV & Match (\%) & TV & Match (\%) & TV & Match (\%) \\
        \midrule
        Uniform smoothing       & 0.167 & 55.0 & 0.150 & 48.3 & 0.196 & 45.0 \\
        Donor pooling           & 0.139 & 58.3 & 0.103 & 53.3 & 0.118 & 50.0 \\
        Pooling with adjustment & 0.136 & 55.0 & 0.103 & 51.7 & 0.116 & 50.0 \\
        \bottomrule
    \end{tabular}
\end{table}

\subsection{Sensitivity to Profile Construction}
\label{app:additional_analyses:construction_checks}

\paragraph{Value extraction and expression labeling.}
We first test how much of the value vocabulary a different extractor recovers. Mistral-24B extracts value names from 540 sentences across three corpora. We embed the names with Qwen3-Embedding-0.6B. Of the 200 most frequent entries in the 1,515-item vocabulary used for this comparison, 94\% have a match among the names extracted by Mistral at cosine similarity $\geq 0.80$. We then compare expression labels assigned to the same sentence--value candidates by a direct Mistral classifier and a two-stage ValueLlama classifier. On 38,004 candidates from 16 groups, the classifiers agree in 40.3\% of cases across the four labels \emph{Support}, \emph{Qualified}, \emph{Rejected}, and \emph{Not Invoked}. Mistral marks the value as invoked in 30.9\% of cases and ValueLlama in 64.6\%.

\paragraph{Confidence filtering and document aggregation.}
On a separate panel of 24 groups, we vary the expression-label confidence threshold on up to 40,000 sampled records per group. Within each group, we rank values by their mean index over the four invoked expression states and compare the ranking with the one obtained without filtering. At threshold 80, the median Spearman correlation across groups is 1.000. At threshold 90, it is 0.947, with 91.9\% of labels retained on average.

We also compare sentence- and document-level aggregation using 5,001 parent texts from each of nine groups. Among document--value pairs with at least two sentences invoking the value, an average of 44\% across groups contain more than one expression mode. Assigning each pair its most frequent invoked mode removes this within-document variation, although the pooled four-state distributions for each group change little (mean JSD approximately $10^{-4}$).

\paragraph{Comparison with Moral Foundations.}
We map value items to five Moral Foundations (\emph{Care}, \emph{Fairness}, \emph{Loyalty}, \emph{Authority}, and \emph{Sanctity}). We compare the resulting group rankings with rankings based on model judgments of stance, topic frequency, and scores from two dictionaries, the \href{https://doi.org/10.3758/s13428-020-01433-0}{extended Moral Foundations Dictionary (eMFD)} and the \href{https://osf.io/xakyw/}{Moral Foundations Dictionary 2.0}. Without seeing group identifiers, Mistral-Small-24B judges whether a passage affirms, is neutral toward, or rejects a foundation. Its 3,780 judgments cover 63 of the 65 group--foundation cells across 13 political and religious groups. Topic frequency and the two dictionaries cover all 65 cells.

For each foundation, we rank groups by each measure and compute its Spearman correlation with the profile ranking. We also compare the scores after subtracting foundation means and then group means from each matrix. Model judgments of stance give the highest mean within-foundation rank correlation. After centering, eMFD and topic frequency have the highest correlations with the profile scores (Table~\ref{tab:external_construct_checks}).

\begin{table}[htbp]
    \centering
    \small
    \caption{Agreement between the profiles and alternative Moral Foundations measures. Spearman $\rho$ is averaged across the five foundations. Pearson $r$ is computed across matched cells after centering by foundation and group.}
    \label{tab:external_construct_checks}
    \begin{tabular}{lrr}
        \toprule
        Measure & Mean Spearman $\rho$ & Centered Pearson $r$ \\
        \midrule
        Model-based stance                    &  0.491   & 0.007 \\
        Topic frequency                       &  0.332   & 0.450 \\
        Extended Moral Foundations Dictionary & $-0.256$ & 0.498 \\
        Moral Foundations Dictionary 2.0      &  0.047   & 0.179 \\
        \bottomrule
    \end{tabular}
\end{table}

%% file: Sections/Appendix/F_limitation.tex
\clearpage
\newpage

\section{Limitation and Impact Statement}
\label{app:limitation}

\subsection{Limitation}
\label{app:limitation:limitation}

\paragraph{Reliance on LLMs.}
We use LLMs to identify value-relevant sentences, assign value items, and annotate expression modes, context states, and relations. Differences in how models interpret phrasing or rhetorical cues can affect the resulting profiles. Even on the same sentence--value pairs, different annotation procedures can assign different expression labels (Appendix~\ref{app:additional_analyses:construction_checks}). Section~\ref{main:validation_of_profiles} compares the annotations with human judgments on a subset of the data and examines how variation in those judgments affects the expression profiles.

\paragraph{Discourse-Level Representation Rather Than Belief Inference.}
The profiles describe how values are expressed in sampled, group-associated discourse. Cultural profiles draw on CulturaX web text, while political and religious profiles draw on Reddit discussions. These sources differ in audience and register, so differences across group categories can also reflect where the text was collected. In the six-country comparison, profiles for the same country differed more across sources, on average, than profiles for different countries within a source (Section~\ref{main:source_dependence}). Comparisons across additional sources would help identify which patterns recur across settings.

\paragraph{Distributional Evaluation.}
GlobalOpinionQA and OpinionQA measure agreement with survey-response distributions over predefined options. In the free-text evaluation, the model answers without seeing the options, and a separate model maps each response back to an option (Appendix~\ref{app:distributional_steering:generative}). Answers assigned to the same option can differ in their wording or reasoning, which this evaluation does not capture.

\paragraph{Data Scale and Computational Requirements.}
After filtering, the corpora contain 141,353 to 1,249,808 sentences per attribute (Table~\ref{tab:data_stats}). Only a subset of sentences invoke a given value, and dividing these observations by context further reduces the support for each comparison. This limits coverage of infrequent values and contexts in smaller corpora. Sentence filtering, value extraction, and annotation also require repeated model inference.

\subsection{Broader Impacts}
\label{app:limitation:braoder_impacts}

Distributional profiles preserve less frequent ways of expressing a value alongside the dominant mode. This can help alignment systems represent variation within a group. However, a system that applies a group profile as a default for every member can reinforce stereotypes and override individual preferences. Downstream applications should allow users to override group-level defaults.

The same profiles could be used to tailor persuasive messages or disinformation to a community, and steering could make generated text resemble that community's discourse. These risks extend to profiles that accurately describe the sampled text, since a description of how values are expressed can also be used to influence that expression.

\subsection{Ethical Concerns \& Safeguards}
\label{app:limitation:ethical_concerns}

We annotate individual sentences from publicly available CulturaX documents and Reddit posts and aggregate the annotations into corpus-level profiles. We do not infer individual beliefs. Because each corpus covers a particular source and period, a profile should not be treated as a fixed characterization of a cultural, political, or religious group.

For the human evaluation, we recruited approximately 280 participants through Prolific and in-person annotation. We screened passages for harmful or sensitive content before annotation. Estimated Prolific pay was \pounds7.20--\pounds8.00 per hour. We used the platform's eligibility filters and requested no additional identifying information. Participants judged how values were expressed in the text without having to disclose their own views.

We plan to release the profiles and code with documentation describing the sources, the temporal scope of the corpora, and the intended use of the profiles as descriptions of group-associated discourse.

%% file: Sections/Appendix/G_license.tex
\section{License}
\label{app:license}

We plan to release the constructed distributional value profiles, trained models, and code under the Apache 2.0 license. The CulturaX dataset ~\cite{nguyen-etal-2024-culturax} is distributed under the terms of the mC4 and OSCAR licenses, and the Reddit data~\cite{baumgartner2020pushshiftredditdataset}  is subject to Reddit's Developer Terms (\url{https://redditinc.com/policies/developer-terms}). Since neither data source permits redistribution of raw text, we do not release the raw samples or their sentence-level annotations. For the profiling model, Reddit's policy restricts public release of models trained directly on raw post content; we therefore plan to release a version of the Stage 1 model trained without Reddit data, while the later stages that rely only on aggregated distributional targets are unaffected by this restriction.